\documentclass{article}
\usepackage{iclr2027_conference,times}
\usepackage{amsmath,amsfonts,bm}

\def\eqref#1{equation~\ref{#1}}
\def\1{\bm{1}}

\DeclareMathAlphabet{\mathsfit}{\encodingdefault}{\sfdefault}{m}{sl}
\SetMathAlphabet{\mathsfit}{bold}{\encodingdefault}{\sfdefault}{bx}{n}

\usepackage{float}
\usepackage{url,graphicx,booktabs}
\usepackage{enumitem}
\usepackage{hyperref}

\usepackage{listings}
\usepackage{xcolor}
\usepackage{listings,xcolor,enumitem,textcomp}
\usepackage{tcolorbox}
\tcbuselibrary{skins,breakable}
\definecolor{ReKeyPromptGray}{HTML}{606060}
\definecolor{ReKeyPromptBlue}{HTML}{2165A6}

\newtcolorbox{rekeypromptbox}[2][]{%
    enhanced,
    breakable,
    colback=gray!3,
    colframe=ReKeyPromptGray,
    colbacktitle=ReKeyPromptGray,
    coltitle=white,
    fonttitle=\small\bfseries,
    fontupper=\small\rmfamily,
    title={#2},
    title after break={#2\ \normalfont\small(continued)},
    boxrule=0.6pt,
    arc=2mm,
    left=7pt,right=7pt,top=6pt,bottom=6pt,
    toptitle=4pt,bottomtitle=4pt,
    before skip=8pt,after skip=8pt,
    parbox=false,
    before upper={\setlength{\parindent}{0pt}\setlength{\parskip}{2pt}\raggedright},
    #1
}

\newcommand{\rekeypromptfield}[1]{\textcolor{ReKeyPromptBlue}{\texttt{#1}}}
\newcommand{\rekeypromptcode}[1]{\texttt{\fontencoding{T1}\selectfont #1}}
\newcommand{\rekeypromptheading}[1]{\par\smallskip\textbf{#1}\par\nobreak}
\newcommand{\rekeypromptpart}[1]{%
    \par\medskip\textbf{#1}\par\nobreak
    {\color{ReKeyPromptGray}\hrule height 0.4pt}\smallskip\nobreak}

\tcbset{rekeycompact/.style={%
    top=4pt,bottom=4pt,toptitle=3pt,bottomtitle=3pt,
    before skip=5pt,after skip=5pt,
    before upper={\setlength{\parindent}{0pt}\setlength{\parskip}{0pt}%
        \raggedright\let\rekeypromptpart\rekeycompactpart}
}}

\lstdefinestyle{rekeypromptjson}{%
    basicstyle=\ttfamily\footnotesize,
    breaklines=true,
    breakatwhitespace=true,
    breakindent=8pt,
    columns=fullflexible,
    keepspaces=true,
    showstringspaces=false,
    upquote=true,
    numbers=none,
    frame=none,
    aboveskip=3pt,
    belowskip=3pt,
    xleftmargin=2pt,
    xrightmargin=2pt
}

\usepackage[T1]{fontenc}

\title{ReKey: Benchmarking and Learning Agentic Keyframe Reflection for Video Generation}

\author{%
Xinghua Lou$^{1,6\ast}$, Junjie Wang$^{2\ast}$, Yitong Hong$^{3,6}$, Gezhong Pan$^{1,6}$, Yifan Yang$^{4}$, \\
\textbf{Yunxin Li$^{2,6}$, Xin Tao$^{5}$, Baotian Hu$^{2,6}$, Zhuotao Tian$^{2,6\dagger}$} \\
{\small $^{1}$University of Science and Technology of China \quad $^{2}$Harbin Institute of Technology (Shenzhen)} \\
{\small $^{3}$Renmin University of China \quad $^{4}$Harbin Institute of Technology (Weihai)} \\
{\small $^{5}$Independent Researcher \quad $^{6}$Shenzhen Loop Area Institute} \\
{\small $^{\ast}$Equal contribution. \quad $^{\dagger}$Corresponding author.} \\
\texttt{Project Page: \url{https://lxh118.github.io/ReKey/}}
}

\iclrfinalcopy

\newcommand{\mypara}[1]{\smallskip\noindent\textbf{#1}}

\begin{document}
\maketitle
\lhead{Accepted as a conference paper at ICLR 2027}
\suppressfloats[t]
\begin{abstract}
Recent video generation models have advanced substantially in visual fidelity and motion modeling, yet generated videos still suffer from semantic and temporal inconsistencies. This limitation has motivated Reflective Video Generation (RVG), a paradigm that introduces explicit reflection and correction into the generation process. We introduce ReKey-Bench to evaluate RVG. It comprises 400 video cases and 784 keyframe evaluation samples, covering keyframe verification, rectification, and downstream video improvement. Evaluation of existing vision-language models (VLMs) on ReKey-Bench reveals that they may overlook visual errors or produce rectifications that violate the keyframe plan. To address these limitations, we propose ReKey, an agent framework for evidence-grounded keyframe reflection.
We train its reflection agent through on-policy self-distillation, providing a frozen teacher with question-answer-evidence (QAE) as privileged context. ReKey achieves gains of 13.3 points in keyframe verification F1 and 15.9 points in keyframe rectification score over Qwen3.5 on ReKey-Bench, while also improving downstream video generation and achieving consistent gains on T2V-CompBench and VBench-2.0.
\end{abstract}

\section{Introduction}
\label{sec:introduction}

\begin{figure}
    \centering
    \includegraphics[width=0.99\linewidth]{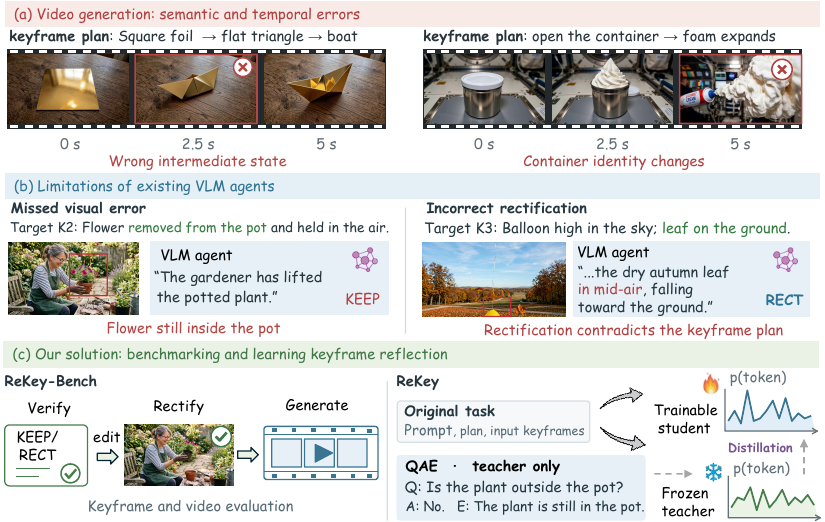}
    \caption{
    \textbf{Method Motivation and Overview.} \textbf{(a)} Video generation models may produce semantic and
    temporal inconsistencies.
    \textbf{(b)} Existing VLM agents may overlook visual errors and
    retain incorrect keyframes, or produce rectifications that
    violate the keyframe plan.
    \textbf{(c)} ReKey-Bench evaluates keyframe verification,
    rectification, and downstream video improvement, while
    ReKey learns evidence-grounded keyframe reflection through
    on-policy self-distillation.
    }
    \label{fig:rekey_motivation}
\end{figure}

Recent video generation models have made remarkable progress in visual fidelity, motion modeling, and instruction following~\citep{wan2025wan,jiang2025vace,wei2026univideo,yuan2026helios}. However, they still struggle with complex prompts, often producing videos with semantic, temporal, and physical inconsistencies~\citep{zhao2025synthetic,shao2025finephys,nam2025optical,feng2025blobgen}. As illustrated in Figure~\ref{fig:rekey_motivation}(a), these inconsistencies can affect intermediate visual states and object identity. These limitations motivate Reflective Video Generation (RVG)~\citep{xue2025phyt2v,huang2026genmac,lee-etal-2026-self,aesr_260820749}.

% \vspace{-1pt}

\begin{figure}
    \centering
    \includegraphics[width=1\linewidth]{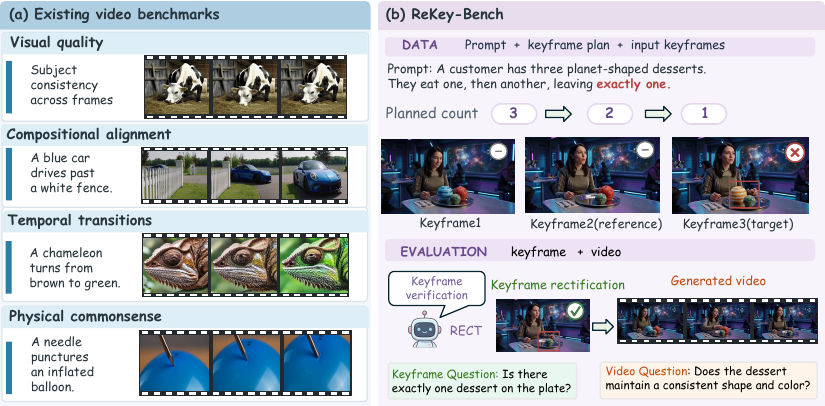}
    \caption{\textbf{Comparison with existing benchmarks.}
    \textbf{(a)} Existing video benchmarks primarily assess generated
    videos, leaving intermediate keyframe verification and
    rectification largely unexamined.
    \textbf{(b)} ReKey-Bench provides keyframe plans, input keyframes,
    verification labels, and evaluation questions for both keyframes
    and videos, supporting the evaluation of keyframe verification,
    rectification, and downstream video improvement.}
    \label{fig:rekey_bench}    
\end{figure}

RVG builds on the visual understanding and reasoning capabilities of
vision-language models (VLMs) and employs them as agents to support planning, visual evaluation,
reflection, and iterative refinement~\citep{
agentic_visual_generation_survey_260906758}.
Such reflection can be applied to the keyframes that guide video
synthesis~\citep{choi2026anchoring,xu2026drawvideo},
enabling agents to identify and rectify deviations from the intended
visual states before generation.
However, existing video benchmarks primarily evaluate generated
videos~\citep{huang2024vbench, feng2025tc}, as illustrated in Figure~\ref{fig:rekey_bench}(a), leaving keyframe
reflection and its impact on downstream video generation largely
unexamined.

% \vspace{-2pt}

\mypara{ReKey-Bench.}
To fill this evaluation gap, we introduce ReKey-Bench, comprising 400 video cases and 784 keyframe evaluation samples. For each sample, the agent examines the video prompt, keyframe plan, current target keyframe, and a preceding reference keyframe when available, then predicts whether correction is needed, provides a visual explanation, and specifies a rectification instruction when necessary. Based on the agent's reflection, the target keyframe is either retained or processed by an image editor, and the resulting keyframes are used to condition video generation. As shown in Figure~\ref{fig:rekey_bench}(b), ReKey-Bench evaluates keyframe verification, rectification, and downstream video improvement.

% \vspace{-2pt}

\mypara{Key Observations.}
Evaluation on ReKey-Bench reveals two limitations in keyframe reflection.
As shown in Figure~\ref{fig:rekey_motivation}(b), an agent may overlook
an unsatisfied visual requirement and retain an incorrect keyframe.
Even when it correctly determines that rectification is needed,
it may produce rectifications that violate the keyframe plan.
Such failures can leave incorrect keyframes in the generation pipeline
and affect downstream video generation.
These findings motivate us to ask:
\textit{Can improving reflection decisions and corrective actions enhance downstream video generation?}

% \vspace{-2pt}

\mypara{Our Solution.}
To address this issue, we propose ReKey, an agent framework
that leverages visual evidence to improve reflection decisions
and corrective actions.
Specifically, we adopt on-policy self-distillation
(OPSD)~\citep{zhao2026selfdistilled} and construct
question-answer-evidence (QAE) as privileged context that
captures the evidence underlying each reflection decision.
Given a video prompt, keyframe plan, and input keyframes,
QAE decomposes the planned visual requirements into targeted
questions and provides corresponding answers grounded in
visual evidence.
As shown in Figure~\ref{fig:rekey_motivation}(c), the student
generates responses from the original inputs, while the
frozen teacher additionally receives QAE and provides
token-level distribution supervision along the same
student-generated prefixes.
QAE is available only to the teacher during distillation,
enabling the student to internalize evidence-grounded
reflection and improve its performance without requiring QAE at inference.

% \vspace{-2pt}

Experiments with Qwen3.5-9B and Qwen3.5-27B~\citep{qwen2026qwen35} show that ReKey consistently improves keyframe verification and rectification on ReKey-Bench, achieving comparable performance to closed-source models such as Gemini 3.1 Pro~\citep{googledeepmind2026gemini31pro}. Evaluations on T2V-CompBench~\citep{sun2025t2v} and VBench-2.0~\citep{zheng2025vbench2} further demonstrate the video-generation performance of ReKey.

In summary, the contributions of this work are as follows:
\begin{itemize}[leftmargin=1.5em, labelsep=0.5em, itemsep=0.3em, topsep=0.3em, parsep=0pt]

\item We introduce ReKey-Bench, which evaluates RVG through editable keyframes and jointly measures keyframe verification,
rectification, and downstream video improvement.

\item We find that existing VLMs do not reliably ground their
reflection decisions and corrective actions in relevant
visual evidence. To address this limitation, we propose ReKey,
an agent framework for evidence-grounded keyframe reflection.
We train its reflection agent through OPSD, providing a frozen
teacher with QAE as privileged context.

\item ReKey improves keyframe verification F1 by 13.3 points, keyframe rectification score by 15.9 points, and downstream video improvement score by 7.0 points over the Qwen3.5-9B baseline, while achieving performance comparable to closed-source models and improving video generation performance on external T2V benchmarks.

\end{itemize}

\section{Preliminary}
\label{sec:preliminary}

This section introduces the task formulation, benchmark, and evaluation protocol for RVG. We first formalize the task and sequential generation process in Sec.~\ref{sec:method_task}. We then present ReKey-Bench in Sec.~\ref{sec:rekey_bench}, followed by the evaluation protocol in Sec.~\ref{sec:eval}.

\subsection{Reflective Video Generation}
\label{sec:method_task}

Given a video prompt $P$ and its corresponding keyframe plan $K$, RVG processes keyframes sequentially in temporal order. For each target keyframe, the processed keyframe from the preceding temporal position provides the visual context for reflection. Conditioned on $P$ and $K$, this process follows a first-order Markov dependency, where reflection at each position depends only on the current target keyframe and the preceding processed keyframe. For the $k$-th target keyframe, we denote the task input as
\begin{equation}
    x_k = \left(P, K, \mathbf{I}_k, \tilde{\mathbf{I}}_{k-1}\right),
\end{equation}
where $\mathbf{I}_k$ is the current target keyframe and $\tilde{\mathbf{I}}_{k-1}$ is the processed keyframe from the preceding temporal position. The latter is omitted for the opening keyframe. A VLM policy $\pi_\theta$ produces a structured response
\begin{equation}
    R_k = \pi_\theta(x_k)
    = \langle v_k, e_k, a_k \rangle,
\end{equation}
where $v_k$ is the verification verdict, $e_k$ is the visual explanation, and $a_k$ is the rectification instruction.
Together, these outputs specify whether a keyframe needs rectification, explain the decision, and describe any required changes.

\mypara{Keyframe Verification and Rectification.}
The verdict $v_k$ determines whether the target keyframe is retained (\texttt{KEEP}) or rectified (\texttt{RECT}). For \texttt{RECT}, the rectification instruction $a_k$ specifies either a local edit for minor errors or regeneration for major errors. A shared image generation and editing model $\Phi$ executes the rectification using the task context. We denote the retained or rectified result as the selected keyframe $\tilde{\mathbf{I}}_k$. The selected keyframe $\tilde{\mathbf{I}}_k$ provides the visual context for the next target keyframe. After all target keyframes are processed, the resulting keyframe sequence is used to condition the video generator. We perform one verification and at most one rectification
for each target keyframe.

\subsection{ReKey-Bench}

\label{sec:rekey_bench}

In this section, we introduce ReKey-Bench, which evaluates
keyframe verification and rectification in RVG, as well as
their effects on downstream video generation.
Below, we describe the benchmark composition and
construction pipeline.

\mypara{Benchmark Overview.}
ReKey-Bench comprises 400 video cases designed to evaluate
the capabilities required for RVG.
Each case contains a video prompt $P$, a keyframe plan $K$,
and the corresponding keyframes.
Each keyframe evaluation sample includes a target keyframe
and a fixed preceding reference keyframe when available.
Each sample is annotated with a verification label for
evaluating $v_k$ and atomic visual questions for assessing
the target keyframe $\mathbf{I}_k$ and the resulting
selected keyframe $\tilde{\mathbf{I}}_k$.
We further provide video-level questions to assess the
downstream video generated from the selected keyframe sequence.

\mypara{Benchmark Construction.}
We construct ReKey-Bench by creating new video scenarios and collecting or rewriting scenarios from existing video benchmarks~\citep{feng2025tc,guan2025etva,sun2025t2v,
zheng2025vbench2,liu2023fetv}. These scenarios guide the construction of video prompts, keyframe plans, and candidate keyframes. We use model-assisted annotation to obtain verification labels and atomic questions for keyframe and video-level evaluation.
Ambiguous or invalid annotations are filtered out, and all retained samples undergo human verification.
This process yields 784 keyframe-level samples from 400 video cases. Details of the data sources, construction pipeline, and annotation process are provided in Appendix~\ref{app:benchmark_details}.

\subsection{Evaluation Protocol}
\label{sec:eval}
We evaluate RVG agents at three levels: keyframe verification,
keyframe rectification, and downstream video improvement.
Together, these evaluations assess whether an agent can
correctly identify flawed keyframes, improve them through
rectification, and ultimately enhance video generation.
We use a fixed image editor $\Phi$ and multimodal
evaluator $\mathcal{J}$ across all methods.

\mypara{Phase I: Keyframe Verification.}
We first evaluate whether the predicted verdict $v_k$
correctly determines if $\mathbf{I}_k$ should be retained
or rectified.
We compare $v_k$ with the ground-truth verification label
and report verification accuracy and F1 score, treating
\texttt{RECT} as the positive class.
Missing or unparseable verdicts are counted as incorrect.

\mypara{Phase II: Keyframe Rectification.}
We next evaluate whether the rectification action improves
the target keyframe.
Following Sec.~\ref{sec:method_task}, $\Phi$ executes $a_k$
for \texttt{RECT} predictions to obtain $\tilde{\mathbf{I}}_k$.
Otherwise, $\mathbf{I}_k$ is retained.
The evaluator $\mathcal{J}$ assesses $\mathbf{I}_k$ and
$\tilde{\mathbf{I}}_k$ using the same atomic questions.
We compute their case-averaged alignment scores, denoted by
$\mathcal{A}_{\mathrm{before}}^{I}$ and
$\mathcal{A}_{\mathrm{after}}^{I}$.
We define the keyframe rectification score as
\begin{equation}
\mathcal{S}_{\mathrm{rect}}^{I}
=
\frac{
\mathcal{A}_{\mathrm{after}}^{I}
-
\mathcal{A}_{\mathrm{before}}^{I}
}{
1-\mathcal{A}_{\mathrm{before}}^{I}
}.
\label{eq:rekey_image_rect_score}
\end{equation}
$\mathcal{S}_{\mathrm{rect}}^{I}$ measures the fraction of
the initial keyframe alignment deficit recovered by rectification.

\mypara{Phase III: Downstream Video Improvement.}
Finally, we evaluate whether the selected keyframe sequence
$\{\tilde{\mathbf{I}}_k\}_k$ improves downstream video generation.
Following Sec.~\ref{sec:method_task}, the selected keyframes
condition the video generator.
We keep the video generator, prompt $P$, and sampling settings
fixed across methods.
\textit{Direct} denotes text-to-video generation from $P$
without keyframe conditioning.
The evaluator $\mathcal{J}$ assesses each generated video
using the corresponding video-level questions.
Let $\mathcal{A}_{m}^{V}$ and
$\mathcal{A}_{\mathrm{Direct}}^{V}$ denote the resulting
case-averaged alignment scores for method $m$ and the
Direct baseline, respectively.
We define the downstream video improvement score as
\begin{equation}
\mathcal{S}_{\mathrm{imp}}^{V}
=
\frac{
\mathcal{A}_{m}^{V}
-
\mathcal{A}_{\mathrm{Direct}}^{V}
}{
1-\mathcal{A}_{\mathrm{Direct}}^{V}
}.
\label{eq:rekey_video_rect_score}
\end{equation}
$\mathcal{S}_{\mathrm{imp}}^{V}$ measures the fraction of
the Direct baseline's remaining alignment deficit recovered
through keyframe-conditioned generation.

% \vspace{-3pt}

\begin{figure}
    \centering
    \includegraphics[width=1\linewidth]{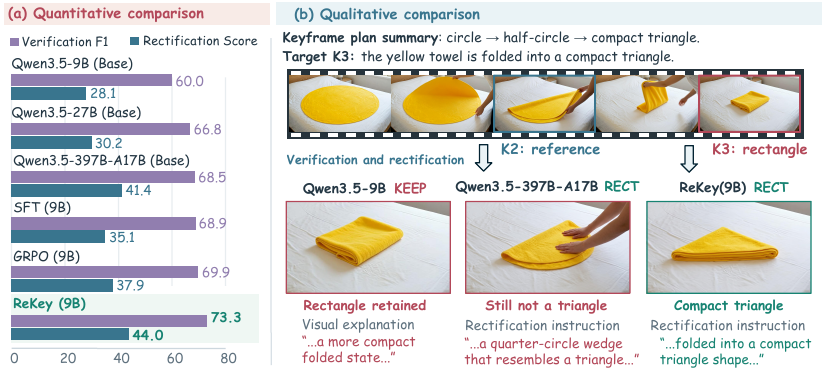}
    \caption{
    \textbf{Empirical Findings on Existing VLMs in RVG.} \textbf{(a)} Quantitative comparison of verification and
    rectification performance across VLM agents.
    \textbf{(b)} An example contrasting missed errors
    and ineffective rectification by existing agents with
    successful rectification by ReKey.}
    \label{fig:reflection_errors}
\end{figure}

\mypara{Empirical Observations.}
Evaluation on ReKey-Bench reveals clear limitations of
existing VLMs in keyframe reflection, as shown in
Figure~\ref{fig:reflection_errors}. They may overlook violations of the intended visual state or produce ineffective corrective actions. Motivated by these observations, we focus on improving downstream video generation through more accurate verification and effective rectification of keyframes. In the following section, we detail how ReKey leverages
task-relevant visual evidence to make these decisions and actions more reliable.

% \vspace{-1pt}

\section{ReKey}
\label{sec:method}

% \vspace{-1pt}

\begin{figure}
    \centering
    \includegraphics[width=1\linewidth]{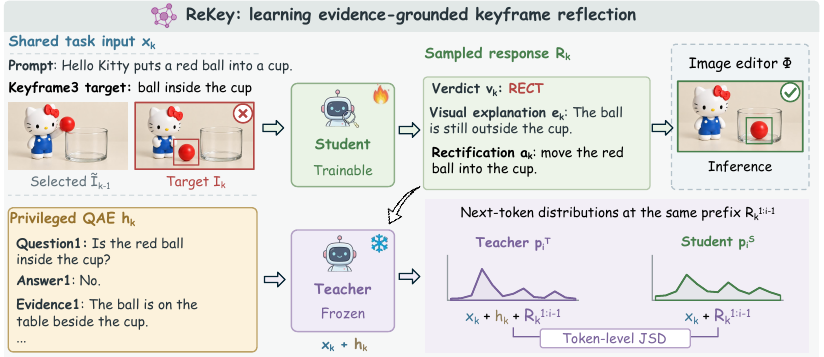}
    \caption{\textbf{Overview of ReKey.}
    Given the video prompt, keyframe plan, preceding reference
    keyframe, and current target keyframe, the student samples
    a verification verdict, visual explanation, and rectification
    instruction.
    A frozen teacher receives the same task input together
    with QAE as privileged context.
    The student is trained by minimizing the Jensen--Shannon
    divergence between their next-token distributions along
    student-generated prefixes.}
    \label{fig:rekey_opsd}
\end{figure}

In this section, we present ReKey, an agent framework for
evidence-grounded keyframe reflection.
We train its reflection agent through OPSD.
In OPSD, privileged context is available only to the teacher
during training, allowing it to provide stronger supervision
while the student operates under the original inference-time
context.
In our setting, question-answer-evidence (QAE) serves as
such privileged context by providing the teacher with
task-relevant visual evidence.
As shown in Figure~\ref{fig:rekey_opsd}, the student generates
responses from $x_k$, while the frozen teacher conditions
additionally on QAE and provides next-token supervision
along the same student-generated prefixes.

% \vspace{-2pt}

\mypara{Privileged Context Construction.}  
Specifically, for the task input $x_k$ defined in Sec.~\ref{sec:method_task}, we define the corresponding
QAE context $h_k$ as a collection of atomic checks of the
visual requirements specified by the video prompt and
keyframe plan. Each entry contains a question specifying one visual
requirement, a yes-or-no answer indicating whether that
requirement is satisfied, and a textual description of the
supporting visual evidence, as illustrated in Figure~\ref{fig:rekey_opsd}. The questions cover both the target state and its change relative to the preceding selected keyframe when available, including satisfied and violated requirements. These atomic answers indicate which individual requirements are satisfied or violated, providing more detailed information
than the overall \texttt{KEEP}/\texttt{RECT} verdict. QAE thus grounds the agent's verdict, explanation, and editing instruction in visual evidence about what to correct and what to preserve.

% \vspace{-2pt}

\mypara{On-Policy Teacher Guidance.}
We use the VLM policy $\pi_\theta$ as the trainable student and its frozen copy $\pi_\theta^\ast$ as the teacher. Without access to $h_k$, the student samples the structured response $R_k$ from $\pi_\theta(\cdot\mid x_k)$. Viewing $R_k$ as its serialized token sequence, let $L$ denote its length. At each token position $i$, let $p_i^{S}$ and $p_i^{T}$ denote the student and teacher next-token probability distributions over the vocabulary, respectively. Both policies condition on the same student-generated prefix $R_k^{1:i-1}$, consisting of the first $i-1$ tokens of $R_k$, while the privileged QAE context $h_k$ is provided only to the teacher:
\begin{equation}
\begin{aligned}
    p_i^{S} &= \pi_\theta(\cdot \mid x_k, R_k^{1:i-1}), \\
    p_i^{T} &= \pi_\theta^\ast(\cdot \mid x_k, h_k, R_k^{1:i-1}).
\end{aligned}
\label{eq:rekey_teacher_student}
\end{equation}
Both distributions are computed over the full vocabulary using the same distillation temperature. Because the prefixes $R_k^{1:i-1}$ are generated by the current student policy, the teacher provides supervision along the student's on-policy trajectory. At inference, the student receives only $x_k$ and produces the structured response $R_k$ defined in Sec.~\ref{sec:method_task}.

\mypara{Token-Level Distillation.}
We minimize the token-averaged Jensen--Shannon divergence (JSD)~\citep{lin1991divergence} between the student and teacher distributions:
\begin{equation}
\mathcal L_{\mathrm{ReKey}}
=
\frac{1}{L}
\sum_{i=1}^{L}
\operatorname{JSD}\!\left(p_i^{S},p_i^{T}\right).
\label{eq:rekey_opsd}
\end{equation}
The loss covers the complete structured response $R_k$, including the verification verdict, visual explanation,
and rectification instruction.
The teacher is frozen, and gradients are propagated only through the student. With this learning objective, ReKey enables the student to ground keyframe verification and rectification in visual
evidence, thereby improving downstream video generation.

\section{Experiments}
\label{sec:experiments}

In this section, we examine whether stronger keyframe reflection leads to better video generation and what supervision drives this improvement. We first establish the effectiveness of ReKey on ReKey-Bench through comparisons with existing VLMs and representative training baselines, and further examine whether it scales to a larger base model. We then evaluate ReKey on T2V-CompBench and VBench-2.0 to assess its text-to-video generation performance. Finally, we compare label, QA, QAE, and length-matched QA+ guidance to examine the roles of atomic QA and visual evidence.

\subsection{Evaluation on ReKey-Bench}
\label{sec:rekey_results}

\mypara{Experimental Setup.}
We compare ReKey with existing VLMs and representative training baselines on ReKey-Bench. The VLM baselines include Qwen3.5 at multiple scales, Kimi K2.6~\citep{kimi2026k26}, and Gemini 3.1 Pro. On Qwen3.5-9B, we further compare against supervised
fine-tuning (SFT), group relative policy optimization
(GRPO)~\citep{shao2024deepseekmathpushinglimitsmathematical},
and label-guided OPSD. SFT is trained on responses generated by the QAE-guided teacher, GRPO uses verification correctness as the reward, and label-guided OPSD provides only the verification label as privileged teacher input. We also apply ReKey to Qwen3.5-27B to examine its effectiveness with a larger base model. All trained variants use the same training data, image editor, video generator, and evaluation protocol. Additional implementation details are provided in Appendix~\ref{app:training_details}.

\begin{table}[t]
\centering\small
\setlength{\tabcolsep}{2.7pt}
\renewcommand{\arraystretch}{1.08}
\caption{\textbf{Results on ReKey-Bench.}
Acc. and F1 measure keyframe verification.
$\mathcal{S}_{\mathrm{rect}}^{I}$ and
$\mathcal{S}_{\mathrm{imp}}^{V}$ denote the keyframe rectification
score and downstream video improvement score, respectively.
In the Training column, \textendash{} denotes no additional
training on our task.
Direct generation is the common baseline for
$\mathcal{S}_{\mathrm{imp}}^{V}$.
The Original keyframes baseline generates videos directly from the three supplied keyframes without reflection.
Best and second-best results are bold and underlined,
respectively.}
\label{tab:rekey-1}
\begin{tabular}{@{}llrrrr@{}}
\toprule
Model & Training & Acc. & F1 &
$\mathcal{S}_{\mathrm{rect}}^{I}$ &
$\mathcal{S}_{\mathrm{imp}}^{V}$ \\
\midrule
\multicolumn{2}{l}{Original keyframes}
& \textendash{} & \textendash{} & \textendash{} & 0.318 \\
\midrule
Qwen3.5-9B & \textendash{}
& 0.759 & 0.600 & 0.281 & 0.368 \\
Qwen3.5-27B & \textendash{}
& 0.823 & 0.668 & 0.302 & 0.416 \\
Qwen3.5-397B-A17B & \textendash{}
& 0.809 & 0.685 & 0.414 & 0.422 \\
Kimi K2.6 & \textendash{}
& 0.825 & 0.713 & 0.468 & 0.423 \\
Gemini 3.1 Pro & \textendash{}
& \underline{0.871} & \textbf{0.829}
& \textbf{0.559} & \textbf{0.493} \\
\midrule
Qwen3.5-9B & SFT
& 0.809 & 0.689 & 0.351 & 0.377 \\
Qwen3.5-9B & GRPO
& 0.804 & 0.699 & 0.379 & 0.386 \\
Qwen3.5-9B & Label-guided OPSD
& 0.719 & 0.545 & 0.274 & 0.367 \\
Qwen3.5-9B & ReKey (Ours)
& 0.832 & 0.733 & 0.440 & 0.438 \\
\midrule
Qwen3.5-27B & ReKey (Ours)
& \textbf{0.872} & \underline{0.800}
& \underline{0.543} & \underline{0.477} \\
\bottomrule
\end{tabular}
\end{table}

\begin{figure}[t]
    \centering
    \includegraphics[page=1,width=1\linewidth]{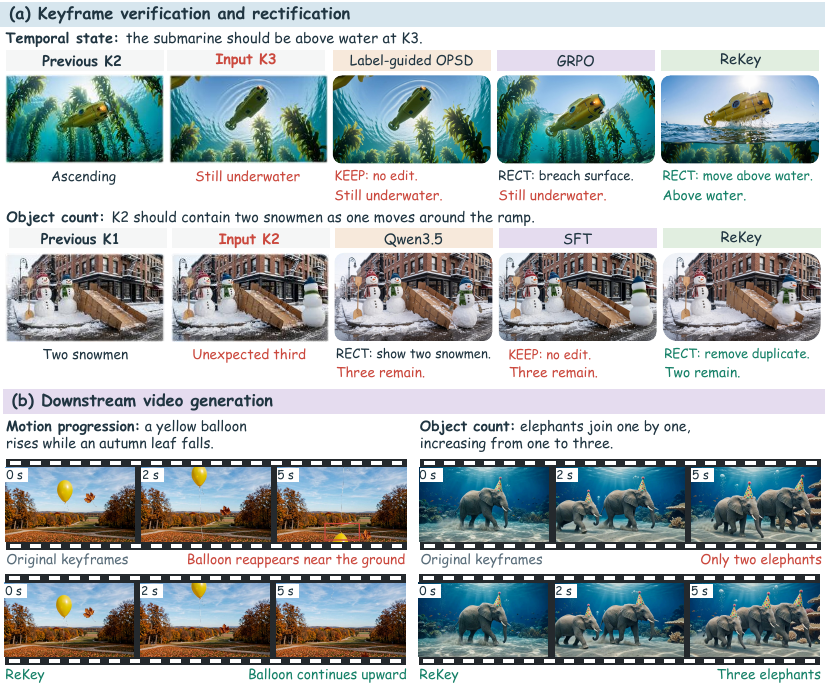}
    \caption{\textbf{(a)} Keyframe verification and rectification across
    different agents.
    \textbf{(b)} Downstream video generation with and without
    keyframe reflection.}
    \label{fig:qualitative}
\end{figure}

\mypara{Main Results.}
As shown in Table~\ref{tab:rekey-1}, ReKey achieves the strongest overall performance among the Qwen3.5-9B training variants, outperforming SFT, GRPO, and label-guided OPSD. Moreover, the resulting 9B agent surpasses Qwen3.5-397B-A17B across all four metrics. The gains remain consistent when ReKey is applied to Qwen3.5-27B, which improves over the base model across all metrics and further narrows the gap to Gemini 3.1 Pro. Figure~\ref{fig:qualitative} provides qualitative comparisons at both keyframe and video levels. Comparison agents may retain flawed keyframes or produce rectified outputs that
still violate the planned requirements. ReKey corrects the illustrated state and object-count errors. Compared with generation conditioned on the original keyframes, ReKey also produces videos that better follow the intended motion progression and object-count changes. All agents shown use Qwen3.5-9B. Additional qualitative examples are provided in
Appendix~\ref{app:qual_results}.

\mypara{Generalization and Evaluation Reliability.}
We further evaluate ReKey with the InternVL3.5-8B backbone
and two alternative video generators, LTX-2.3 and Wan2.1-VACE,
where it achieves the highest scores across all evaluated metrics
(Appendix~\ref{app:revision_backends}).
Beyond the primary Gemini 3.1 Pro evaluator, we assess the same
outputs using Qwen3.8-27B, GLM-5.3-Flash, and DeepSeek V4.1 Flash.
We also conduct a blinded human study on a category-balanced
sample of 50 ReKey-Bench cases.
Method identifiers are anonymized before evaluation.
ReKey ranks first under both human and automated evaluation
(Appendix~\ref{app:evaluator_robustness}).

\subsection{Evaluation on T2V Benchmarks}
\label{sec:t2v_results}

\mypara{Experimental Setup.}
We evaluate ReKey on selected
dimensions of T2V-CompBench and VBench-2.0, covering
compositional changes, temporal relations, numeracy,
and physical consistency. For each prompt, the agent constructs a keyframe plan and the shared image model generates the first keyframe. Conditioned on this keyframe, MiniMax H3~\citep{minimax2026h3} generates an initial video, from which the remaining target keyframes are sampled. Following the RVG process in Sec.~\ref{sec:method_task}, all target keyframes are sequentially verified and either retained or rectified. The resulting keyframes then condition final video generation.

Our ReKey configuration uses Qwen3.5-9B for planning
and reflection, with QAE-guided OPSD applied to the
reflection agent. We compare this configuration with Direct generation and representative inference-time optimization methods, including SCMAPR~\citep{yang-etal-2026-scmapr}, VPO~\citep{vpo_250320491}, SSPO from RAPO++~\citep{rapo_plus_plus_251020206}, PhyT2V~\citep{xue2025phyt2v}, and NEWTON~\citep{feng2026newton}. We report both Qwen3.5-9B and Gemini 3.1 Pro configurations
for these optimization baselines, except VPO, which uses its trained VPO-5B model. All methods use MiniMax H3. We use Qwen3.8-27B~\citep{qwen2026qwen38} for VLM-based evaluation on both benchmarks. Further details are provided in Appendix~\ref{app:external_protocol}.

\begin{table}[t]
\centering\small
\setlength{\tabcolsep}{2pt}
\renewcommand{\arraystretch}{1.15}
\caption{\textbf{Results on T2V-CompBench.}
ReKey uses Qwen3.5-9B trained with QAE-guided OPSD.
SSPO uses five inference-time optimization rounds;
PhyT2V and NEWTON use one adapted feedback-and-regeneration round.
Best and second-best results are bold and underlined, respectively.}
\label{tab:rekey-2}
\begin{tabular*}{\linewidth}{@{\extracolsep{\fill}}llccccc@{\hspace{8pt}}c@{}}
\toprule
Method & Model & Cons. Attr. & Dyn. Attr. & Spatial Rel. &
Motion Bind. & Numeracy & \makebox[26pt][c]{Avg.} \\
\midrule
Direct & \textendash{}
& 0.764 & 0.271 & 0.669 & 0.407 & 0.352 & 0.492 \\
VPO & VPO-5B
& 0.863 & 0.308 & 0.621 & 0.397 & 0.498 & 0.537 \\
SCMAPR & Qwen3.5-9B
& 0.855 & 0.401 & 0.729 & 0.388 & 0.527 & 0.580 \\
SCMAPR & Gemini 3.1 Pro
& 0.866 & 0.412 & 0.728 & 0.396 & 0.519 & 0.584 \\
SSPO & Qwen3.5-9B
& 0.830 & 0.317 & 0.699 & 0.393 & 0.512 & 0.550 \\
SSPO & Gemini 3.1 Pro
& 0.866 & 0.373 & 0.727 & 0.423 & \underline{0.626} & 0.603 \\
PhyT2V & Qwen3.5-9B
& 0.814 & 0.287 & 0.683 & 0.410 & 0.425 & 0.524 \\
PhyT2V & Gemini 3.1 Pro
& 0.864 & \underline{0.418} & \textbf{0.737} & 0.424 & 0.594 & 0.608 \\
NEWTON & Qwen3.5-9B
& 0.823 & 0.299 & 0.683 & 0.376 & 0.448 & 0.526 \\
NEWTON & Gemini 3.1 Pro
& \underline{0.878} & 0.404 & \underline{0.736} & \underline{0.461} & 0.606 & \underline{0.617} \\
\midrule
ReKey (Ours) & Qwen3.5-9B
& \textbf{0.927} & \textbf{0.429} & 0.699 & \textbf{0.522} & \textbf{0.800} & \textbf{0.675} \\
\bottomrule
\end{tabular*}
\end{table}

\begin{table}[t]
\centering\small
\setlength{\tabcolsep}{1.5pt}
\renewcommand{\arraystretch}{1.15}
\caption{\textbf{Results on VBench-2.0.}
ReKey uses Qwen3.5-9B trained with QAE-guided OPSD.
SSPO uses five inference-time optimization rounds;
PhyT2V and NEWTON use one adapted feedback-and-regeneration round.
Best and second-best results are bold and underlined, respectively.}
\label{tab:rekey-3}
\begin{tabular*}{\linewidth}{@{\extracolsep{\fill}}llccccccc@{}}
\toprule
Method & Model & Dyn. Attr. & Dyn. Rel. & Motion Order &
Material & Mechanics & Thermotics & Avg. \\
\midrule
Direct & \textendash{}
& 0.604 & 0.609 & 0.263 & 0.240 & 0.491 & 0.260 & 0.411 \\
VPO & VPO-5B
& 0.637 & 0.391 & 0.515 & 0.460 & 0.596 & 0.480 & 0.513 \\
SCMAPR & Qwen3.5-9B
& 0.637 & 0.667 & 0.404 & 0.500 & 0.614 & 0.600 & 0.570 \\
SCMAPR & Gemini 3.1 Pro
& 0.626 & \textbf{0.739} & 0.505 & 0.580 & \underline{0.649} & 0.600 & 0.617 \\
SSPO & Qwen3.5-9B
& 0.505 & 0.478 & 0.374 & 0.540 & 0.561 & 0.520 & 0.496 \\
SSPO & Gemini 3.1 Pro
& 0.648 & 0.522 & 0.414 & 0.520 & \textbf{0.667} & \underline{0.640} & 0.568 \\
PhyT2V & Qwen3.5-9B
& 0.516 & 0.493 & 0.374 & 0.440 & 0.509 & 0.440 & 0.462 \\
PhyT2V & Gemini 3.1 Pro
& \underline{0.681} & \underline{0.725} & 0.455 & 0.580 & 0.632 & \textbf{0.660} & 0.622 \\
NEWTON & Qwen3.5-9B
& 0.549 & 0.536 & 0.323 & 0.480 & 0.456 & 0.380 & 0.454 \\
NEWTON & Gemini 3.1 Pro
& \textbf{0.692} & \textbf{0.739} & \underline{0.556} & \underline{0.600} & 0.596 & 0.620 & \underline{0.634} \\
\midrule
ReKey (Ours) & Qwen3.5-9B
& \underline{0.681} & \underline{0.725} & \textbf{0.576} & \textbf{0.640} & 0.632 & 0.580 & \textbf{0.639} \\
\bottomrule
\end{tabular*}
\end{table}

\mypara{Main Results.}
As shown in Tables~\ref{tab:rekey-2} and~\ref{tab:rekey-3}, ReKey achieves the highest average scores among the evaluated methods: 0.675 on T2V-CompBench and 0.639 on VBench-2.0, compared with 0.580 and 0.570 for the strongest baselines using the same Qwen3.5-9B backbone, respectively. The resulting 9B agent also outperforms all evaluated Gemini 3.1 Pro-based baselines in average score on both benchmarks. ReKey leads in consistent and dynamic attribute binding, motion binding, and numeracy on T2V-CompBench, and in motion order and material on VBench-2.0. These results demonstrate the effectiveness of ReKey for text-to-video generation under this evaluation setting.

\mypara{Additional Comparisons.}
We further compare five reflection agents within the same
generation pipeline, with the other components, settings, and
budgets held fixed. We also compare ReKey with six baselines using Ref2VA for both initial and final video generation.
ReKey achieves the highest mean score on both benchmarks in
these comparisons. Detailed results and paired confidence
intervals are provided in Appendix~\ref{app:revision_external}
(Tables~\ref{tab:revision_external_agents}
and~\ref{tab:revision_ref2va}).

\subsection{Effects of QAE Guidance}
\label{sec:qae_ablation}

We progressively enrich the privileged guidance provided to the frozen teacher, from the overall verification label to atomic QA and further to QAE. As shown in Table~\ref{tab:ablation-guidance}, atomic QA substantially improves both verification and keyframe rectification over label-only guidance. Incorporating visual evidence further strengthens these capabilities and yields the best downstream video improvement. The length-matched QA+ variant remains inferior to QAE, indicating that increased prompt length alone does not account for QAE's gains. These results demonstrate that atomic decomposition and visual evidence provide complementary supervision for learning more reliable keyframe reflection.
With OPSD held fixed, these comparisons assess the contribution of
teacher guidance. A matched-image intervention further tests sensitivity
to visual violations. Replacing a valid target keyframe with its
invalid counterpart produces a larger mean increase in \texttt{RECT}
probability for QAE than QA (Appendix~\ref{app:evidence_probe},
Figure~\ref{fig:visual_evidence}). Paired confidence intervals for the
guidance ablation are reported in Appendix~\ref{app:main_uncertainty}
(Table~\ref{tab:app_main_ci}).

\begin{table}[ht]
\centering\small
\setlength{\tabcolsep}{5pt}
\renewcommand{\arraystretch}{1.15}
\caption{\textbf{Effects of teacher guidance on ReKey-Bench.}
All variants use Qwen3.5-9B with the same training data and
training budget. QA+ repeats atomic QA to match the
teacher-prompt length of QAE without introducing visual evidence. Best results are bold.}
\label{tab:ablation-guidance}
\begin{tabular*}{0.92\linewidth}{@{\extracolsep{\fill}}lrrrr@{}}
\toprule
Teacher guidance & Acc. & F1 &
$\mathcal{S}_{\mathrm{rect}}^{I}$ &
$\mathcal{S}_{\mathrm{imp}}^{V}$ \\
\midrule
Verification label & 0.719 & 0.545 & 0.274 & 0.367 \\
Atomic QA & 0.795 & 0.649 & 0.356 & 0.359 \\
QA+ (length-matched) & 0.781 & 0.628 & 0.367 & 0.378 \\
Atomic QAE (ReKey) &
\textbf{0.832} & \textbf{0.733} &
\textbf{0.440} & \textbf{0.438} \\
\bottomrule
\end{tabular*}
\end{table}

\section{Conclusion}
\label{sec:conclusion}

We study agentic keyframe reflection in RVG and introduce
ReKey-Bench, which evaluates keyframe verification,
rectification, and downstream video improvement.
Evaluation on ReKey-Bench reveals that existing VLMs do not
consistently ground their reflection decisions and corrective
actions in the visual evidence relevant to each requirement.
To address this limitation, we propose ReKey, an agent framework
for evidence-grounded keyframe reflection.
We train its reflection agent through OPSD, providing a frozen
teacher with QAE as privileged context.
ReKey consistently improves keyframe verification, rectification,
and downstream video generation with both Qwen3.5-9B and
Qwen3.5-27B, and further improves performance on T2V-CompBench
and VBench-2.0.
These results demonstrate the importance of grounding reflection
in task-relevant visual evidence for reliable rectification
and improved video generation.

\mypara{Limitations.}
Our reflection pipeline relies on a fixed downstream image editor
and video generator, so errors introduced during image editing or
temporal synthesis cannot be fully eliminated by keyframe
reflection alone. In addition, our video evaluation focuses on
adherence to specified visual and temporal requirements, so gains
in these metrics may not always translate into perceptually
salient improvements in visual quality or motion naturalness.

\clearpage

\section*{Ethics Statement}

This paper introduces ReKey-Bench and ReKey to improve the reliability of video generative models by helping agents diagnose and correct visual and temporal errors in intermediate keyframes. Potential positive impacts include reducing semantic, physical, and compositional inconsistencies in creative, educational, and assistive video generation applications. Potential risks include enabling more capable image-editing and video-generation pipelines that could be misused to create misleading synthetic media. We encourage deployment with provenance tracking, watermarking, access controls, and safeguards aligned with applicable policies. All human evaluations were conducted with anonymized method identifiers and voluntary annotators under standard research protocols.

\section*{AI Assistance}

We used large language models to assist with language editing and manuscript organization, including improving grammar, clarity, and presentation. Generative AI models were also used to support the construction of ReKey-Bench and the training data, including video prompts, keyframe plans, visual samples, and question-answer-evidence annotations, as described in the paper. The authors take full responsibility for the final manuscript, data, analyses, claims, and references.

\section*{Reproducibility Statement}

Data construction and benchmark composition are detailed in
Appendix~\ref{app:benchmark_details}, and training settings and evaluation
details in Appendix~\ref{app:training_details}.
Appendix~\ref{app:prompts} provides the inference, teacher-guidance, and
evaluation prompt templates. Additional results and analyses are reported in Appendix~\ref{app:additional_quantitative}.
ReKey-Bench and model weights are publicly available, and the code will be released via the project page at
\url{https://lxh118.github.io/ReKey/}.

\bibliography{reference}
\bibliographystyle{iclr2027_conference}
\clearpage
 
\appendix
\suppressfloats[t]

\begin{center}
    {\Large\bfseries Supplementary Material\par}
\end{center}
\vspace{1em}

\newcommand{\appmainline}[3]{%
    \noindent\textbf{#1\quad #2}\dotfill #3\par}
\newcommand{\appsubline}[3]{%
    \noindent\hspace{1.6em}#1\quad #2\dotfill #3\par}

\appmainline{A}{Related Work}
            {\pageref{app:related_work}}

\appmainline{B}{Data Construction and ReKey-Bench}
            {\pageref{app:benchmark_details}}
\appsubline{B.1}{Data Sources and Construction}
           {\pageref{app:data_construction}}
\appsubline{B.2}{ReKey-Bench Composition}
           {\pageref{app:rekey_bench_composition}}
\appsubline{B.3}{ReKey-Bench Examples}
           {\pageref{app:bench_qual}}

\appmainline{C}{Additional Results and Analysis}
            {\pageref{app:additional_quantitative}}
\appsubline{C.1}{Effectiveness of Keyframe Reflection}
           {\pageref{app:evidence_probe}}
\appsubline{C.2}{Reliability of ReKey-Bench Evaluation}
           {\pageref{app:main_uncertainty}}
\appsubline{C.3}{MLLM and Human Evaluation}
           {\pageref{app:evaluator_robustness}}
\appsubline{C.4}{Additional Reflection Agent Comparisons}
           {\pageref{app:additional_agents}}

\appsubline{C.5}{Comparisons on External Benchmarks}
           {\pageref{app:revision_external}}
\appsubline{C.6}{Generalization Experiments}
           {\pageref{app:revision_backends}}

\appmainline{D}{Training and Evaluation Details}
           {\pageref{app:training_details}}
\appsubline{D.1}{Training Setup}
          {\pageref{app:optimization}}
\appsubline{D.2}{Evaluation Implementation}
          {\pageref{app:eval_protocol}}
          
\appmainline{E}{Additional Qualitative Results}
            {\pageref{app:qual_results}}
\appsubline{E.1}{Keyframe Verification and Rectification}
           {\pageref{app:keyframe_qual}}
\appsubline{E.2}{Downstream Video Comparisons}
           {\pageref{app:video_qual}}
\appsubline{E.3}{Failure Cases}
           {\pageref{app:failure_cases}}

\appmainline{F}{Prompt Details}
            {\pageref{app:prompts}}
\appsubline{F.1}{Student Inference Prompt}
           {\pageref{app:student_prompt}}
\appsubline{F.2}{Teacher Guidance}
           {\pageref{app:teacher_prompt}}
\appsubline{F.3}{Keyframe Evaluation Prompt}
           {\pageref{app:evaluation_prompts}}
\appsubline{F.4}{Video Evaluation Prompt}
           {\pageref{app:video_evaluation_prompt}}

\section{Related Work}
\label{app:related_work}

\vspace{-2pt}

\mypara{Video Generation.}
Video foundation models, such as Wan and HunyuanVideo, have made substantial progress in visual quality, motion modeling, and text-to-video alignment through large-scale training~\citep{wan2025wan,kong2024hunyuanvideo}.
Beyond text-only generation, visual conditioning provides finer control over appearance and temporal structure~\citep{fang2025invideo,wang2025keyvid}.
VACE enables reference-conditioned generation and video editing, while UniVideo unifies video understanding, generation, and editing through multimodal instructions~\citep{jiang2025vace,wei2026univideo}.
More structured visual conditions further constrain how scene states evolve over time. Generative Inbetweening synthesizes motion between specified keyframes~\citep{wang2025generative}, while PoseFuse3D-KI introduces 3D human guidance for controllable keyframe interpolation~\citep{guo2025controllablehumancentrickeyframeinterpolation}. Anchor Frame Bridging selects intermediate anchor frames to improve semantic continuity between the first and last frames~\citep{hou2026anchor}, and Frame Guidance supports frame-level conditions including keyframes, sketches, and depth maps~\citep{jang2026frame}.
DrawVideo and SmartDirector further organize long-form generation using storyboard-derived or multiple keyframes to control narrative progression~\citep{xu2026drawvideo,zhang2026smartdirector}. CineVerse uses scene and shot plans to synthesize consistent cinematic keyframes~\citep{phung2026cineverse}.
Collectively, these methods provide structured mechanisms for translating textual and visual conditions into coherent videos. Our work focuses on a complementary problem: verifying whether candidate keyframes satisfy the planned visual states and temporal progression, and rectifying violations before video synthesis.

\vspace{-2pt}

\mypara{Reflective Video Generation.}
Reflection and corrective feedback have been explored in image generation through reason--reflect--rectify workflows~\citep{wang2026r3}, reflection-guided refinement~\citep{zhuo2025reflection}, and learned agentic search~\citep{feng2026gen}. Recent work incorporates planning, evaluation, and iterative refinement into different stages of video generation~\citep{
agentic_visual_generation_survey_260906758,soni2025videoagent,
liu2025bootstrapping,physagent_260716355,yang2026spiral,
choi2025we,song2026vqqa}.
GENMAC uses multi-agent verification and redesign to iteratively improve compositional video generation~\citep{huang2026genmac}, while SCMAPR combines multi-agent prompt refinement with semantic verification~\citep{yang-etal-2026-scmapr}.
VPO learns prompt optimization from supervised data and preference feedback~\citep{vpo_250320491}, while RAPO++ integrates training-data-aligned prompt refinement, test-time feedback, and prompt-rewriter fine-tuning~\citep{rapo_plus_plus_251020206}. Agentic image-to-video optimization uses multimodal feedback to refine prompts and search generation settings~\citep{beyond_trial_and_error_260812290}.
PhyT2V iteratively improves physical consistency through feedback, and NEWTON trains a planner to coordinate physics-aware tools and verification~\citep{xue2025phyt2v,feng2026newton}.
VideoCoCo generates simulated drafts through agent-produced Blender programs to guide subsequent video editing~\citep{videococo_260727380}.
Other approaches directly rectify visual errors.
VideoRepair detects text-to-video misalignment and selectively regenerates problematic regions~\citep{lee-etal-2026-self}, while AESR uses edited frames as visual references to rectify semantic errors in generated videos~\citep{aesr_260820749}.
Within this broader class, we focus on sequential keyframe verification and rectification conditioned on the video prompt, keyframe plan, and preceding selected keyframe when available. To train the keyframe verification and rectification policy, we build on on-policy self-distillation (OPSD), where a teacher is conditioned on privileged information and its next-token distributions are distilled along student-generated prefixes~\citep{zhao2026selfdistilled}.
Recent multimodal extensions incorporate different forms of privileged visual information, including recoverable visual cues in ViCuR, crop-conditioned perception in Vision-OPD, and evidence frames for video understanding in Video-OPSD~\citep{tian2026vicur,yuan2026vision,wang2026video}.

\mypara{Benchmarks for Video Generation and Reflection.}
Existing video-generation benchmarks evaluate complementary aspects of generated videos~\citep{liu2024evalcrafter}.
VBench and VBench++ assess visual quality, temporal consistency, and semantic alignment~\citep{huang2024vbench,huang2025vbench++}.
T2V-CompBench and GenAI-Bench evaluate compositional requirements, while TC-Bench focuses on temporal changes in objects, attributes, and relations~\citep{sun2025t2v,li2024genai,feng2025tc}.
FETV supports fine-grained video evaluation across prompts categorized by content, controllable attributes, and complexity~\citep{liu2023fetv}, while ETVA measures text-video alignment through atomic question answering~\citep{guan2025etva}.
VBench-2.0 extends video evaluation to intrinsic faithfulness, including physical and commonsense consistency, while VideoPhy and T2VPhysBench further assess physical plausibility and compliance with physical laws~\citep{zheng2025vbench2,bansal2025videophy,guo2025t2vphysbench}. Learned evaluators such as VideoScore and VideoScore2 provide automated assessments~\citep{he2024videoscore,he2025videoscore2}, while VideoGen-Eval and VideoArgus use agents to structure video evaluation and feedback~\citep{yang2025videogen,videoargus_260805485}.
These benchmarks primarily evaluate generated outputs.
In contrast, R$^3$-Bench explicitly evaluates verification and rectification in image generation~\citep{wang2026r3}.
ReKey-Bench extends reflection evaluation to video generation by separately assessing keyframe verification, keyframe rectification, and downstream video improvement under shared generation and evaluation backends.
This staged evaluation reveals whether more accurate
keyframe verification and more effective rectification
improve downstream video alignment. Table~\ref{tab:revision_prior_work}
summarizes the distinctions between ReKey and related methods.

\begin{table}[!htbp]
\centering
\footnotesize
\setlength{\tabcolsep}{3pt}
\renewcommand{\arraystretch}{1.15}
\caption{\textbf{Comparison with related reflection and distillation methods.}}
\label{tab:revision_prior_work}
\begin{tabular}{@{}lcccl@{}}
\toprule
Feature & R$^3$-Bench & Vision-OPD & Video-OPSD & ReKey \\
\midrule
Verification and rectification
& $\checkmark$ & \textemdash & \textemdash
& $\checkmark$ (Sec.~\ref{sec:method_task}) \\

Privileged on-policy distillation
& \textemdash & $\checkmark$ & $\checkmark$
& $\checkmark$ (Sec.~\ref{sec:method}, Fig.~\ref{fig:rekey_opsd}) \\

Plan-conditioned keyframe reflection
& \textemdash & \textemdash & \textemdash
& $\checkmark$ (Sec.~\ref{sec:method_task}) \\

Atomic QAE teacher guidance
& \textemdash & \textemdash & \textemdash
& $\checkmark$ (Sec.~\ref{sec:method}, Fig.~\ref{fig:rekey_opsd}) \\

Keyframe-to-video evaluation
& \textemdash & \textemdash & \textemdash
& $\checkmark$ (Sec.~\ref{sec:eval}, Fig.~\ref{fig:rekey_bench}, Tab.~\ref{tab:rekey-1}) \\
\bottomrule
\end{tabular}
\end{table}
\par

\section{Data Construction and ReKey-Bench}
\label{app:benchmark_details}

In this section, we first describe the data construction
process. We then summarize the composition of ReKey-Bench
and present representative benchmark examples.

\begin{figure}
    \centering
    \includegraphics[width=\linewidth]
        {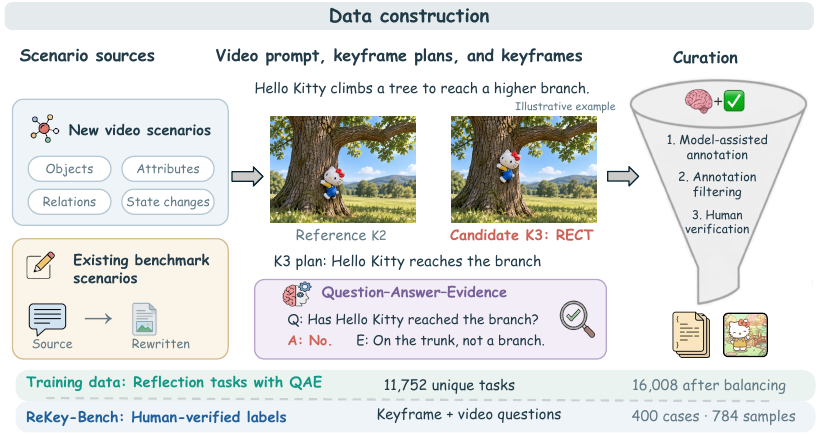}
    \caption{\textbf{Data construction.}
    We construct video prompts and keyframe plans from
    video scenarios, generate videos, and extract keyframes.
    Using the videos and keyframes alongside the prompts
    and plans, we construct and verify questions, answers,
    and visual evidence.
    The verified annotations form the training data and
    ReKey-Bench, with all retained benchmark samples
    additionally verified by humans.}
    \label{fig:app_data_construction}
\end{figure}

\subsection{Data Sources and Construction}
\label{app:data_construction}

Figure~\ref{fig:app_data_construction} summarizes the data
construction process.
For training, we create new video scenarios by combining
requirements on objects, attributes, relations, and state
changes, and collect or rewrite scenarios from TC-Bench,
ETVA, and FETV. ReKey-Bench includes newly created scenarios and scenarios collected or rewritten from TC-Bench, ETVA, T2V-CompBench,
VBench-2.0, and FETV. We reserve its original scenarios and their rewritten variants for evaluation and exclude all associated samples from training. For both training data and ReKey-Bench, Gemini 3.1 Pro
converts each scenario into a video prompt and a keyframe
plan specifying opening, intermediate, and final states.
After verifying the prompts and plans, we use them to
guide video generation and extract the opening,
intermediate, and final frames from each source video
as candidate keyframes for reflection.

To assess whether the generated content satisfies the
intended visual requirements, we construct atomic questions
using the video prompt, keyframe plan, source video, and
extracted keyframes.
Keyframe questions assess the requirements at the
corresponding stage, while video questions assess subjects,
attributes, states, and transitions throughout the sequence.
After the questions are verified, Gemini 3.1 Pro answers
them and provides supporting visual evidence.
For training, the keyframe questions, their answers, and
the supporting evidence form question--answer--evidence
(QAE) annotations.

To reduce annotation errors, Gemini 3.1 Pro verifies its
generated answers, followed by three additional verification
rounds with Qwen3.8-27B.
We retain only QAE annotations validated by Gemini and
confirmed in all three Qwen rounds.
The verified answers directly determine the keyframe
verification label: \texttt{KEEP} if all atomic requirements
for the target keyframe are satisfied, and \texttt{RECT}
if at least one is violated.
This ties each label to the individual visual requirements
and their supporting evidence.
We further manually verify all retained ReKey-Bench samples.

\subsection{ReKey-Bench Composition}
\label{app:rekey_bench_composition}

\begin{figure}[t]
    \centering
    \includegraphics[width=\linewidth]
        {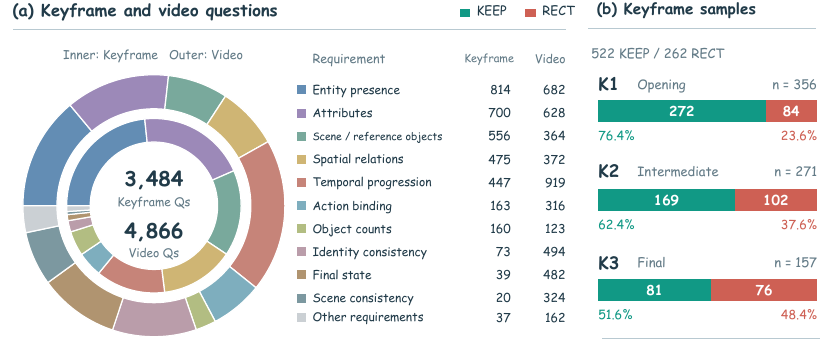}
    \caption{\textbf{Composition of ReKey-Bench.}
    \textbf{(a)} Counts and distributions of 3,484 keyframe
    questions (inner ring) and 4,866 video questions
    (outer ring) by visual requirement; each ring is
    normalized within its question set.
    \textbf{(b)} \texttt{KEEP}/\texttt{RECT} distributions
    across opening (K1), intermediate (K2), and final (K3)
    stages, covering 784 keyframe evaluation samples
    from 400 cases.}
    \label{fig:app_benchmark_composition}
\end{figure}

Following the construction and verification process
described above, we obtain ReKey-Bench with 400 cases
and 784 keyframe evaluation samples. The benchmark
provides 3,484 keyframe questions and 4,866 video questions.
As shown in Figure~\ref{fig:app_benchmark_composition}(a),
these questions cover diverse visual requirements,
including entity presence, attributes, spatial relations,
object counts, and temporal progression.
Entity presence and attributes are the two largest
categories among keyframe questions, while video questions
place greater relative emphasis on temporal progression,
identity consistency, and final states.
Together, these questions assess visual requirements
at individual keyframe stages as well as consistency
and temporal progression throughout the video.

To ensure reliable evaluation, we require the preceding
keyframes to satisfy their planned visual requirements.
Specifically, K2 samples require a valid K1, while K3
samples require valid K1 and K2 keyframes.
Samples with inconsistent model verification results
are also excluded.
After applying these criteria, we retain 784 evaluation
samples, of which 522 are labeled \texttt{KEEP} and
262 are labeled \texttt{RECT}.
As shown in Figure~\ref{fig:app_benchmark_composition}(b),
these samples are distributed across three keyframe stages:
356 opening (K1), 271 intermediate (K2), and 157 final (K3)
samples.

\subsection{ReKey-Bench Examples}
\label{app:bench_qual}

\begin{figure}[p]
    \centering
    \includegraphics[
        width=\linewidth,
        height=0.93\textheight,
        keepaspectratio
    ]{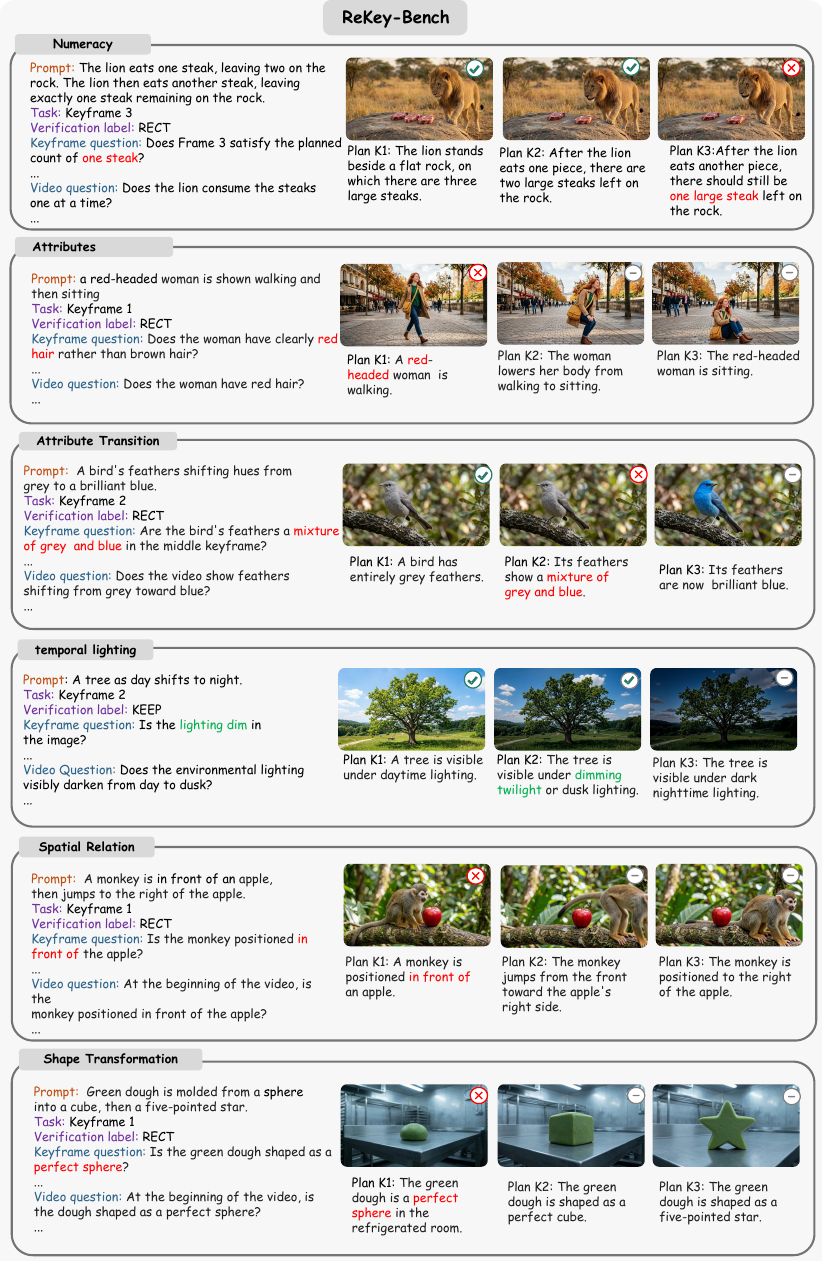}
     \caption{\textbf{Visualizations of ReKey-Bench.}
    Representative examples include video prompts, keyframe
    plans, corresponding keyframes, verification labels
    for the target keyframes, and keyframe and video questions.}
    \label{fig:app_bench_example}
\end{figure}

To illustrate the samples and evaluation questions
summarized above, we present six ReKey-Bench examples
in Figure~\ref{fig:app_bench_example}.
These examples involve visual requirements such as object
counts, attributes, spatial relations, lighting, and shape
changes.
For each case, we use a video prompt and a three-stage
keyframe plan to specify the intended visual states.
Against these requirements, we indicate whether the target
keyframe needs rectification through its
\texttt{KEEP}/\texttt{RECT} label.
In the figure, check marks indicate keyframes that satisfy
their planned requirements, crosses indicate violations,
and dashes denote keyframes not evaluated in the illustrated
task.
To complement the overall verification label, we provide
atomic keyframe questions that assess individual visual
requirements. We also provide video evaluation questions
to measure downstream video improvement.

\section{Additional Results and Analysis}
\label{app:additional_quantitative}

In this section, we first examine the effectiveness of keyframe
reflection and the reliability of ReKey-Bench evaluation.
We then assess performance across multiple evaluators and compare
additional reflection agents.
Additional external comparisons and generalization experiments are
reported in Appendices~\ref{app:revision_external}
and~\ref{app:revision_backends}.

\subsection{Effectiveness of Keyframe Reflection}
\label{app:evidence_probe}

\begin{figure}[!htb]
    \centering
    \includegraphics[width=\linewidth]
        {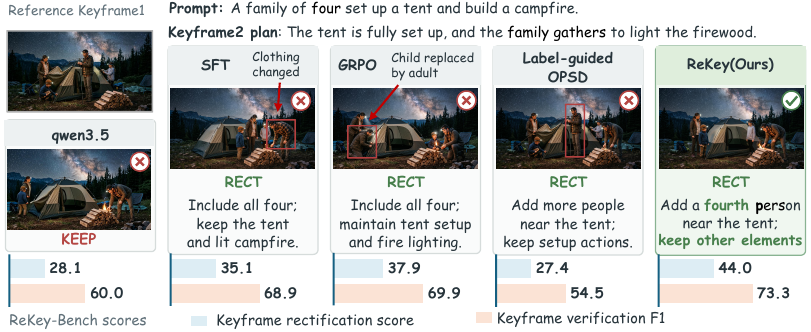}
    \caption{\textbf{Keyframe verification and rectification
    under different training strategies.}
    The base agent misses the error, while SFT, GRPO, and
    label-guided OPSD identify the need for rectification
    but produce edited keyframes that violate participant-count
    or cross-keyframe consistency requirements.
    ReKey restores the required participant count while
    preserving consistency with the preceding keyframe. All agents use Qwen3.5-9B, and instructions are abbreviated.}
    \label{fig:opsd_observation}
\end{figure}

\mypara{Verification and Rectification.}
Figure~\ref{fig:opsd_observation} contrasts verification
and rectification across Qwen3.5-9B agents.
ReKey restores all four participants while preserving
their appearances and identities; the compared agents
miss the error or violate count or consistency requirements.
Across ReKey-Bench, we compute the weighted fractions
of initially unmet requirements corrected and initially
satisfied requirements violated, using the question weights
underlying the main alignment scores.
ReKey corrects $50.86\%$ of unmet requirements, compared
with $38.19\%$ for Base and $46.65\%$ for GRPO,
while violating $1.24\%$ of initially satisfied requirements,
versus $1.82\%$ and $1.57\%$, respectively.
These results show that ReKey corrects more errors
while better preserving valid content.

\mypara{Sensitivity to Visual Evidence.}
To examine the role of visual evidence in the verification
decisions illustrated above, we use matched pairs of valid
and invalid target keyframes from ReKey-Bench.
We compare the base Qwen3.5-9B model with OPSD variants
using verification labels (Label), atomic question--answer
pairs (QA), and question--answer--evidence (QAE) as teacher
guidance, with QAE corresponding to ReKey.
All models are evaluated without privileged guidance.
For each pair, we hold the task text, preceding reference
keyframe when available, and response prefix fixed.
We then measure how much the probability of predicting
\texttt{RECT} increases when the valid target keyframe
is replaced by the invalid one:
\begin{equation}
\Delta_{\mathrm{evidence}}
=
p(\texttt{RECT}\mid I_{\mathrm{invalid}})
-
p(\texttt{RECT}\mid I_{\mathrm{valid}}),
\label{eq:evidence_gap}
\end{equation}
where $I_{\mathrm{valid}}$ and $I_{\mathrm{invalid}}$
denote the paired target keyframes, and
$p(\texttt{RECT}\mid I)$ is the probability of
\texttt{RECT} normalized over \texttt{KEEP} and \texttt{RECT}.
A larger positive $\Delta_{\mathrm{evidence}}$ indicates
greater separation between valid and invalid keyframes.

\begin{figure}[!htb]
    \centering
    \includegraphics[width=\linewidth]
        {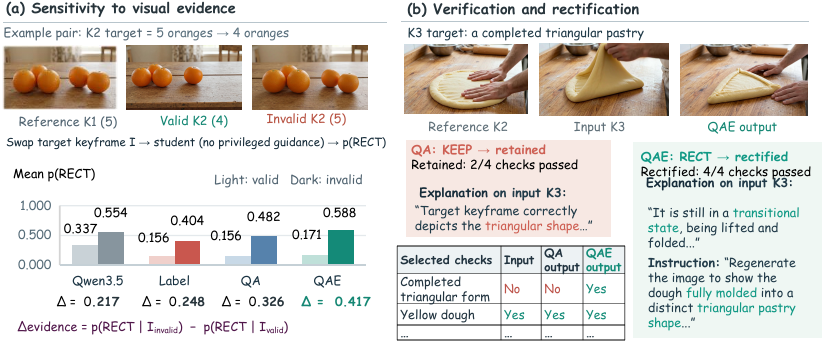}
    \caption{\textbf{Visual evidence in keyframe verification
    and rectification.}
    \textbf{(a)} Mean probabilities of predicting
    \texttt{RECT} for matched valid--invalid target-keyframe
    pairs under a fixed task context and response prefix.
    \textbf{(b)} Qualitative comparison of verification
    and rectification with QA-guided OPSD and ReKey.
    All agents use Qwen3.5-9B.
    Label, QA, and QAE denote teacher-guidance variants
    used during OPSD training, with QAE corresponding
    to ReKey.}
    \label{fig:visual_evidence}
\end{figure}

Figure~\ref{fig:visual_evidence}(a) shows that ReKey
achieves the largest mean probability increase,
indicating greater sensitivity to visual differences
that require rectification.
In the example in Figure~\ref{fig:visual_evidence}(b),
QA-guided OPSD retains an incorrect keyframe, while
ReKey identifies the visual discrepancy and produces
a rectified keyframe that satisfies the planned requirements.
Together, these results support the effectiveness of
QAE guidance in grounding verification and rectification
in task-relevant visual evidence.

\mypara{Keyframe-Video Correlation.}
\label{app:keyframe_video_transfer}
Finally, we examine whether improvements in keyframe
alignment are associated with downstream video gains.
We measure ReKey's keyframe alignment changes relative
to the input keyframes under independent evaluation,
and its video gains over generation conditioned on
the original three keyframes under sequential RVG.
The gains are positively correlated, with a Spearman
correlation of $0.239$
(95\% case-bootstrap CI: $[0.136, 0.336]$).
Relative to generation from the original keyframes,
the mean gain in $\mathcal{S}_{\mathrm{imp}}^{V}$ is
$0.246$ for cases with improved keyframe alignment
and $0.065$ for the remaining cases.
Together, these analyses demonstrate that ReKey
improves keyframe verification and rectification
and produces downstream videos that better satisfy
the intended visual requirements.

\subsection{Reliability of ReKey-Bench Evaluation}
\label{app:main_uncertainty}

\mypara{Paired Confidence Intervals.}
To assess the statistical reliability of the main
comparisons, we estimate paired confidence intervals
for the performance differences between ReKey and
the comparison methods.
Table~\ref{tab:app_main_ci} reports these differences
and their 95\% bootstrap confidence intervals against
Base, SFT, GRPO, Label-guided OPSD, QA, and QA+,
all using Qwen3.5-9B.
QA+ denotes the length-matched QA guidance variant.
We perform 10,000 paired bootstrap resamples over
the 400 cases, retaining all tasks and questions within
each sampled case and using identical resamples across
methods.
Each resample recomputes verification accuracy, F1,
and both normalized scores, including their baseline
denominators.

The intervals for verification accuracy and downstream
video improvement lie above zero for all six comparisons.
The intervals for verification F1 and keyframe rectification
also lie above zero, except in the comparison with GRPO,
where they include zero.
These results support the statistical reliability
of ReKey's gains in verification accuracy and
downstream video improvement.

\begin{table}[!htb]
\centering
\small
\setlength{\tabcolsep}{2pt}
\renewcommand{\arraystretch}{1.15}
\caption{\textbf{Paired case-level confidence intervals.}
For each metric, $\Delta$ is ReKey minus the column method;
the following row gives its 95\% bootstrap interval.
Differences are computed from unrounded scores.
F1 uses \texttt{RECT} as the positive class.
Label, QA, and QA+ denote the corresponding OPSD
teacher-guidance variants.}
\label{tab:app_main_ci}
\begin{tabular*}{\linewidth}{@{\extracolsep{\fill}}lcccccc@{}}
\toprule
Metric & Base & SFT & GRPO & Label & QA & QA+ \\
\midrule
$\Delta$ Acc.
& +0.073 & +0.023 & +0.028 & +0.112 & +0.037 & +0.051 \\
{\fontsize{8}{9.5}\selectfont 95\% CI}
& {\fontsize{8}{9.5}\selectfont [0.0436, 0.1020]}
& {\fontsize{8}{9.5}\selectfont [0.0013, 0.0453]}
& {\fontsize{8}{9.5}\selectfont [0.0051, 0.0516]}
& {\fontsize{8}{9.5}\selectfont [0.0833, 0.1413]}
& {\fontsize{8}{9.5}\selectfont [0.0143, 0.0600]}
& {\fontsize{8}{9.5}\selectfont [0.0254, 0.0767]} \\
\midrule
$\Delta$ F1
& +0.132 & +0.044 & +0.034 & +0.187 & +0.084 & +0.105 \\
{\fontsize{8}{9.5}\selectfont 95\% CI}
& {\fontsize{8}{9.5}\selectfont [0.0850, 0.1815]}
& {\fontsize{8}{9.5}\selectfont [0.0118, 0.0781]}
& {\fontsize{8}{9.5}\selectfont [-0.0038, 0.0707]}
& {\fontsize{8}{9.5}\selectfont [0.1407, 0.2339]}
& {\fontsize{8}{9.5}\selectfont [0.0439, 0.1244]}
& {\fontsize{8}{9.5}\selectfont [0.0620, 0.1500]} \\
\midrule
$\Delta\mathcal{S}_{\mathrm{rect}}^{I}$
& +0.159 & +0.089 & +0.060 & +0.166 & +0.084 & +0.073 \\
{\fontsize{8}{9.5}\selectfont 95\% CI}
& {\fontsize{8}{9.5}\selectfont [0.0841, 0.2340]}
& {\fontsize{8}{9.5}\selectfont [0.0248, 0.1534]}
& {\fontsize{8}{9.5}\selectfont [-0.0089, 0.1292]}
& {\fontsize{8}{9.5}\selectfont [0.0884, 0.2450]}
& {\fontsize{8}{9.5}\selectfont [0.0149, 0.1499]}
& {\fontsize{8}{9.5}\selectfont [0.0002, 0.1457]} \\
\midrule
$\Delta\mathcal{S}_{\mathrm{imp}}^{V}$
& +0.069 & +0.061 & +0.052 & +0.071 & +0.079 & +0.060 \\
{\fontsize{8}{9.5}\selectfont 95\% CI}
& {\fontsize{8}{9.5}\selectfont [0.0305, 0.1078]}
& {\fontsize{8}{9.5}\selectfont [0.0194, 0.1047]}
& {\fontsize{8}{9.5}\selectfont [0.0131, 0.0901]}
& {\fontsize{8}{9.5}\selectfont [0.0317, 0.1110]}
& {\fontsize{8}{9.5}\selectfont [0.0411, 0.1196]}
& {\fontsize{8}{9.5}\selectfont [0.0137, 0.1068]} \\
\bottomrule
\end{tabular*}
\end{table}

\mypara{Performance across Keyframe Stages.}
We further examine how these improvements vary across
the opening (K1), intermediate (K2), and final (K3)
stages in Table~\ref{tab:app_stage}.
ReKey achieves the highest verification accuracy,
F1, and keyframe rectification score at K1,
the highest verification scores at K2,
and the highest rectification score at K3.
GRPO leads in rectification at K2 and verification
at K3.
Across all three stages, ReKey improves over the
base model on every metric, demonstrating consistent
benefits throughout the keyframe sequence.

\begin{table}[!htb]
\centering
\small
\setlength{\tabcolsep}{3pt}
\renewcommand{\arraystretch}{1.15}
\caption{\textbf{Keyframe verification and rectification
by stage.}
All methods use Qwen3.5-9B.
F1 uses \texttt{RECT} as the positive class.
Task counts are shown in the column headers.
Bold and underlined values indicate the best and
second-best results in each column, respectively.}
\label{tab:app_stage}
\begin{tabular*}{\linewidth}{@{\extracolsep{\fill}}lccccccccc@{}}
\toprule
& \multicolumn{3}{c}{K1 (356 tasks)}
& \multicolumn{3}{c}{K2 (271 tasks)}
& \multicolumn{3}{c}{K3 (157 tasks)} \\
\cmidrule(lr){2-4}
\cmidrule(lr){5-7}
\cmidrule(l){8-10}
Method
& Acc. & F1 & $\mathcal{S}_{\mathrm{rect}}^{I}$
& Acc. & F1 & $\mathcal{S}_{\mathrm{rect}}^{I}$
& Acc. & F1 & $\mathcal{S}_{\mathrm{rect}}^{I}$ \\
\midrule
Base
& 0.767 & 0.435 & -0.021
& 0.779 & 0.684 & 0.345
& 0.707 & 0.662 & 0.379 \\
SFT
& \underline{0.829} & \underline{0.555} & 0.162
& \underline{0.797} & \underline{0.734} & 0.393
& 0.783 & 0.754 & 0.472 \\
GRPO
& 0.815 & 0.459 & 0.023
& 0.764 & 0.731 & \textbf{0.465}
& \textbf{0.847} & \textbf{0.842} & \underline{0.585} \\
Label
& 0.666 & 0.287 & 0.009
& 0.775 & 0.681 & 0.371
& 0.745 & 0.683 & 0.401 \\
QA
& 0.806 & 0.481 & \underline{0.196}
& 0.775 & 0.684 & 0.398
& 0.803 & 0.767 & 0.482 \\
QA+
& 0.772 & 0.382 & 0.153
& 0.790 & 0.711 & 0.414
& 0.783 & 0.746 & 0.520 \\
\midrule
ReKey
& \textbf{0.834} & \textbf{0.576} & \textbf{0.246}
& \textbf{0.827} & \textbf{0.777} & \underline{0.450}
& \underline{0.834} & \underline{0.819} & \textbf{0.612} \\
\bottomrule
\end{tabular*}
\end{table}

\newpage
\subsection{MLLM and Human Evaluation}
\label{app:evaluator_robustness}

Method identifiers are anonymized in all automated evaluator inputs.
We rescore the existing outputs of all seven Qwen3.5-9B reflection
agents with GLM-5.3-Flash and DeepSeek V4.1 Flash, covering 784
independent keyframe tasks and 400 video cases. The evaluation uses
the same 3,484 keyframe questions and 4,866 video questions as the
Gemini 3.1 Pro and Qwen3.8-27B evaluations.
Table~\ref{tab:app_evaluator_robustness} reports the results under
all four evaluators. ReKey achieves the highest keyframe rectification
and video improvement scores under every evaluator.
We further assess agreement with blinded human judgments on
keyframes and videos in Tables~\ref{tab:revision_human_image}
and~\ref{tab:revision_human_video}, respectively.

\begin{table}[!htbp]
\centering
\footnotesize
\setlength{\tabcolsep}{3pt}
\renewcommand{\arraystretch}{1.15}
\caption{\textbf{Performance under different evaluators.} All reflection agents use Qwen3.5-9B. Each cell reports $\mathcal{S}_{\mathrm{rect}}^{I}$ / $\mathcal{S}_{\mathrm{imp}}^{V}$.}
\label{tab:app_evaluator_robustness}
\begin{tabular}{@{}lrrrr@{}}
\toprule
Reflection agent & Gemini 3.1 Pro & Qwen3.8-27B & GLM-5.3-Flash & DeepSeek V4.1 Flash \\
\midrule
Base & 0.281 / 0.368 & 0.301 / 0.561 & 0.341 / 0.585 & 0.298 / 0.568 \\
SFT & 0.351 / 0.377 & 0.415 / 0.564 & 0.478 / 0.555 & 0.356 / 0.547 \\
GRPO & 0.379 / 0.386 & 0.420 / 0.586 & 0.498 / 0.592 & 0.322 / 0.559 \\
Label-guided OPSD & 0.274 / 0.367 & 0.313 / 0.574 & 0.377 / 0.568 & 0.238 / 0.549 \\
QA-guided OPSD & 0.356 / 0.359 & 0.411 / 0.566 & 0.433 / 0.561 & 0.381 / 0.563 \\
QA+-guided OPSD & 0.367 / 0.378 & 0.373 / 0.575 & 0.439 / 0.579 & 0.327 / 0.484 \\
ReKey & 0.440 / 0.438 & 0.489 / 0.616 & 0.552 / 0.600 & 0.393 / 0.611 \\
\bottomrule
\end{tabular}
\end{table}

\mypara{Human Evaluation and Agreement.}
We conduct a blinded study on a category-balanced sample of
50 ReKey-Bench cases across Base, SFT, GRPO, Label-guided OPSD,
and ReKey, all using Qwen3.5-9B. The materials are divided into
eight batches, each independently rated by three annotators,
for 24 annotators in total. Factual yes/no answers are aggregated
by majority vote. Human scores follow the same case-level
aggregation and normalized metrics as automated scores, using
human-rated original keyframes and Direct videos as the respective
baselines. We compare method rankings using Spearman correlation
(SROCC) and Kendall's $\tau_b$ (KROCC) across the five methods,
based on 368 common keyframe questions and 537 common video
questions. Fleiss' $\kappa$~\citep{fleiss1971agreement}, computed
from raw votes on all items with three ratings, including the
original-keyframe and Direct-video conditions, is 0.847 for
keyframes and 0.796 for videos.
Tables~\ref{tab:revision_human_image}
and~\ref{tab:revision_human_video} show that ReKey ranks first
under human evaluation and all four automated evaluators.
Ranking agreement is stronger for keyframes than for videos.

\begin{table}[!htbp]
\centering
\footnotesize
\setlength{\tabcolsep}{5pt}
\renewcommand{\arraystretch}{1.15}
\caption{\textbf{Human and automated keyframe evaluation on 50 cases.} All rows report $\mathcal{S}_{\mathrm{rect}}^{I}$.}
\label{tab:revision_human_image}
\begin{tabular}{@{}lrrrrrrr@{}}
\toprule
Evaluator & Base & SFT & GRPO & Label-guided & ReKey & SROCC & KROCC \\
\midrule
Gemini 3.1 Pro & 0.270 & 0.245 & 0.382 & 0.208 & 0.470 & 0.900 & 0.800 \\
Qwen3.8-27B & 0.287 & 0.360 & 0.266 & 0.192 & 0.536 & 0.700 & 0.600 \\
GLM-5.3-Flash & 0.354 & 0.322 & 0.495 & 0.234 & 0.608 & 0.900 & 0.800 \\
DeepSeek V4.1 Flash & 0.355 & 0.412 & 0.386 & 0.305 & 0.549 & 0.900 & 0.800 \\
Human & 0.227 & 0.232 & 0.242 & 0.136 & 0.435 & -- & -- \\
\bottomrule
\end{tabular}
\end{table}

\begin{table}[!htbp]
\centering
\footnotesize
\setlength{\tabcolsep}{5pt}
\renewcommand{\arraystretch}{1.15}
\caption{\textbf{Human and automated video evaluation on 50 cases.} All rows report $\mathcal{S}_{\mathrm{imp}}^{V}$.}
\label{tab:revision_human_video}
\begin{tabular}{@{}lrrrrrrr@{}}
\toprule
Evaluator & Base & SFT & GRPO & Label-guided & ReKey & SROCC & KROCC \\
\midrule
Gemini 3.1 Pro & 0.305 & 0.214 & 0.362 & 0.282 & 0.430 & 0.500 & 0.400 \\
Qwen3.8-27B & 0.561 & 0.567 & 0.596 & 0.565 & 0.684 & 0.300 & 0.200 \\
GLM-5.3-Flash & 0.663 & 0.659 & 0.678 & 0.692 & 0.795 & 0.100 & 0.000 \\
DeepSeek V4.1 Flash & 0.679 & 0.496 & 0.644 & 0.639 & 0.822 & 0.700 & 0.600 \\
Human & 0.625 & 0.601 & 0.595 & 0.587 & 0.698 & -- & -- \\
\bottomrule
\end{tabular}
\end{table}
\par
\subsection{Additional Reflection Agent Comparisons}
\label{app:additional_agents}

We compare ReKey with AESR~\citep{aesr_260820749}
and VideoRepair~\citep{lee-etal-2026-self} on ReKey-Bench,
adapting both methods to keyframe reflection with shared
image editing and video generation backends.
Evaluation follows the protocols in Appendix~\ref{app:eval_protocol}.
Table~\ref{tab:additional_agents} shows that ReKey
outperforms Base, AESR, and VideoRepair across all four
metrics with Qwen3.5-9B.
In our Qwen3.5-9B adaptation, AESR predicts
\texttt{RECT} for all valid responses.
With Gemini 3.1 Pro, AESR and VideoRepair obtain
higher verification and keyframe rectification scores,
while ReKey achieves the highest downstream video
improvement score.

\begin{table}[t]
\centering
\small
\setlength{\tabcolsep}{3pt}
\renewcommand{\arraystretch}{1.08}
\caption{\textbf{Additional reflection agent comparisons
on ReKey-Bench.}
Base denotes Qwen3.5-9B using the standard keyframe
reflection prompt without additional training. The Gemini configuration of ReKey uses the same reflection pipeline without additional training.
Bold values indicate the best result within each model group.}
\label{tab:additional_agents}
\begin{tabular*}{\linewidth}{@{\extracolsep{\fill}}llrrrr@{}}
\toprule
Method & Model & Acc. & F1 &
$\mathcal{S}_{\mathrm{rect}}^{I}$ &
$\mathcal{S}_{\mathrm{imp}}^{V}$ \\
\midrule
Base & Qwen3.5-9B
& 0.759 & 0.600 & 0.281 & 0.368 \\
AESR & Qwen3.5-9B
& 0.334 & 0.501 & 0.183 & 0.350 \\
VideoRepair & Qwen3.5-9B
& 0.615 & 0.445 & 0.018 & 0.369 \\
ReKey (Ours) & Qwen3.5-9B
& \textbf{0.832} & \textbf{0.733}
& \textbf{0.440} & \textbf{0.438} \\
\midrule
AESR & Gemini 3.1 Pro
& \textbf{0.895} & \textbf{0.856} & 0.569 & 0.466 \\
VideoRepair & Gemini 3.1 Pro
& 0.883 & 0.843 & \textbf{0.642} & 0.477 \\
ReKey (w/o training) & Gemini 3.1 Pro
& 0.871 & 0.829 & 0.559 & \textbf{0.493} \\
\bottomrule
\end{tabular*}
\end{table}

\subsection{Comparisons on External Benchmarks}
\label{app:revision_external}

\mypara{Reflection Agent Comparison.}
We compare Base Qwen3.5-9B, SFT, GRPO, Label-guided OPSD, and ReKey
within the same generation pipeline. All agents share the planning
procedure, initial assets, image editor, video generator, generation
settings, and reflection and editing budgets. We evaluate 250
T2V-CompBench cases and 300 VBench-2.0 cases, selecting 50 cases per
dimension using a fixed-seed hash ordering of case IDs.
Table~\ref{tab:revision_external_agents} reports the results.
ReKey achieves the highest mean score on both benchmarks.

\mypara{Scoring and Uncertainty.}
Scores follow the original benchmark aggregation over each method's
valid results. We estimate paired 95\% confidence intervals for
ReKey's improvement over each comparator using cases with valid
scores for both methods. Case resampling is paired within each
benchmark dimension, and the dimension differences are averaged
with the same dimension weights as the benchmark score.
Scores are reported as percentages and intervals in percentage points.

\begin{table}[!htbp]
\centering
\footnotesize
\setlength{\tabcolsep}{4pt}
\renewcommand{\arraystretch}{1.15}
\caption{\textbf{Reflection agents within the same ReKey pipeline.}
The fixed evaluation subset contains 250 T2V-CompBench and
300 VBench-2.0 cases. Scores are reported as percentages.
Confidence intervals are for paired differences computed as
ReKey minus each comparator, expressed in percentage points.}
\label{tab:revision_external_agents}
\begin{tabular}{@{}lrrrr@{}}
\toprule
Method & T2V-CompBench & 95\% CI & VBench-2.0 & 95\% CI \\
\midrule
Base & 66.56 & $[+0.95,+6.70]$ & 66.36 & $[-0.01,+8.78]$ \\
SFT & 66.96 & $[+0.44,+6.40]$ & 68.56 & $[-2.01,+6.76]$ \\
GRPO & 67.09 & $[+0.60,+6.19]$ & 66.21 & $[+0.37,+8.41]$ \\
Label-guided OPSD & 66.52 & $[+1.08,+6.61]$ & 67.00 & $[-0.67,+7.33]$ \\
ReKey & 69.93 & -- & 70.33 & -- \\
\bottomrule
\end{tabular}
\end{table}

\mypara{Ref2VA Baseline Comparison.}
In Tables~\ref{tab:rekey-2} and~\ref{tab:rekey-3},
configurations with reference keyframes use Ref2VA,
while text-only configurations use FL2VA in
\texttt{t2va} mode. We additionally compare ReKey with
six baselines under the same two-stage Ref2VA generation procedure,
using one reference image for coarse video generation and three
keyframes for final video generation. The baselines share the same
unedited candidate keyframes, while ReKey verifies and corrects its
candidates. Each optimization method retains its own procedure and
obtains any required video feedback from Ref2VA-generated videos.
ReKey (w/o reflection) omits keyframe verification and rectification.
We evaluate all cases in the selected benchmark dimensions: 1,000 from T2V-CompBench and 416 from VBench-2.0.
Table~\ref{tab:revision_ref2va} shows that ReKey achieves the highest
average score on both benchmarks when the baselines also use Ref2VA.

\begin{table}[!htbp]
\centering
\footnotesize
\setlength{\tabcolsep}{4pt}
\renewcommand{\arraystretch}{1.15}
\caption{\textbf{Baseline comparisons using Ref2VA.} SCMAPR, SSPO, PhyT2V, and NEWTON use Qwen3.5-9B, while VPO uses VPO-5B. Scores and paired confidence intervals follow the convention in Table~\ref{tab:revision_external_agents}.}
\label{tab:revision_ref2va}
\begin{tabular}{@{}lrrrr@{}}
\toprule
Method & T2V-CompBench & 95\% CI & VBench-2.0 & 95\% CI \\
\midrule
ReKey (w/o reflection) & 65.94 & $[+0.38,+2.80]$ & 58.35 & $[+2.41,+8.69]$ \\
SCMAPR & 65.10 & $[+1.06,+3.83]$ & 59.07 & $[+1.37,+8.30]$ \\
SSPO & 64.71 & $[+1.58,+4.09]$ & 59.53 & $[+0.79,+7.94]$ \\
PhyT2V & 65.82 & $[+0.48,+2.96]$ & 57.77 & $[+2.96,+9.30]$ \\
NEWTON & 64.58 & $[+1.66,+4.27]$ & 60.00 & $[+0.56,+7.15]$ \\
VPO & 65.57 & $[+0.60,+3.31]$ & 61.17 & $[-1.05,+6.47]$ \\
ReKey & 67.54 & -- & 63.89 & -- \\
\bottomrule
\end{tabular}
\end{table}

\subsection{Generalization Experiments}
\label{app:revision_backends}

Qwen3.8-27B evaluates keyframe and video alignment in
all comparisons in this subsection, following the
protocol in Appendix~\ref{app:eval_protocol}.

\mypara{VLM Generalization.}
We train InternVL3.5-8B reflection agents and evaluate them on ReKey-Bench with Qwen-Image-2.1 and prompt enhancement (PE).
All InternVL variants share the same editing configuration and
MiniMax H3 video generator. We use the independent keyframe and
sequential video protocols in Appendix~\ref{app:eval_protocol}.
As shown in Table~\ref{tab:revision_internvl}, ReKey achieves the
highest scores across all four metrics under this backbone and
editing configuration.

\begin{table}[!htbp]
\centering
\small
\setlength{\tabcolsep}{9pt}
\renewcommand{\arraystretch}{1.15}
\caption{\textbf{InternVL3.5-8B reflection agents on ReKey-Bench.} All methods use Qwen-Image-2.1 + PE for image editing and MiniMax H3 for video generation.}
\label{tab:revision_internvl}
\begin{tabular}{@{}lrrrr@{}}
\toprule
Reflection agent & Acc. & F1 & $\mathcal{S}_{\mathrm{rect}}^{I}$ & $\mathcal{S}_{\mathrm{imp}}^{V}$ \\
\midrule
Base & 0.6824 & 0.4000 & 0.1731 & 0.4913 \\
SFT & 0.7003 & 0.5011 & 0.2900 & 0.5529 \\
GRPO & 0.6620 & 0.5276 & 0.3089 & 0.5385 \\
Label-guided OPSD & 0.6913 & 0.4039 & 0.1288 & 0.5272 \\
ReKey & 0.7054 & 0.5497 & 0.3320 & 0.5724 \\
\bottomrule
\end{tabular}
\end{table}

\mypara{Video Generator Generalization.}
We evaluate LTX-2.3 on all 400 ReKey-Bench cases and Wan2.1-VACE
on a fixed 100-case subset. Reflection agents use Qwen3.5-9B.
For each generator, video improvement is measured relative to its
own text-only Direct baseline on the same cases. U3 uses the
original three keyframes without reflection or editing.
ReKey achieves the highest video improvement score with both
generators, as shown in Table~\ref{tab:revision_generators}.

\begin{table}[!htbp]
\centering
\small
\setlength{\tabcolsep}{12pt}
\renewcommand{\arraystretch}{1.15}
\caption{\textbf{Video improvement with alternative generators.} Entries report $\mathcal{S}_{\mathrm{imp}}^{V}$. The LTX-2.3 and Wan2.1-VACE evaluations cover 400 and 100 cases, respectively.}
\label{tab:revision_generators}
\begin{tabular}{@{}lrr@{}}
\toprule
Method & LTX-2.3 & Wan2.1-VACE \\
\midrule
Direct (text-only) & 0.0000 & 0.0000 \\
U3 (original keyframes) & 0.5549 & 0.2948 \\
SFT & 0.5933 & 0.3361 \\
GRPO & 0.6075 & 0.3401 \\
Label-guided OPSD & 0.5604 & 0.2975 \\
ReKey & 0.6386 & 0.3603 \\
\bottomrule
\end{tabular}
\end{table}

\section{Training and Evaluation Details}
\label{app:training_details}

% \vspace{-1pt}

In this section, we first describe the training setup for ReKey. We then explain how we calculate keyframe and video scores and describe the evaluation settings for external T2V benchmarks.

% \vspace{-1pt}

\subsection{Training Setup}
\label{app:optimization}

We train ReKey's reflection agent using QAE-guided OPSD.
For Qwen3.5-9B, we apply LoRA on eight RTX 5090 GPUs,
keeping the visual encoder and aligner frozen.
We report checkpoints after 2,000 training steps
for the 9B methods and 1,000 steps for ReKey
with Qwen3.5-27B. Table~\ref{tab:app_training_hyperparameters} lists the detailed hyperparameters for 9B ReKey. ReKey samples one response per prompt, while GRPO samples eight. Under these training settings, ReKey achieves approximately $6.9\times$ GRPO's prompt throughput while obtaining higher keyframe reflection scores.

% \vspace{-1pt}

\begin{table}[t]
\centering
\small
\setlength{\tabcolsep}{3pt}
\renewcommand{\arraystretch}{1.12}
\caption{\textbf{Training hyperparameters for ReKey with Qwen3.5-9B.}}
\label{tab:app_training_hyperparameters}
\begin{tabular}{@{}p{0.34\linewidth}p{0.23\linewidth}p{\dimexpr0.43\linewidth-4\tabcolsep\relax}@{}}
\toprule
\textbf{Hyperparameter} & \textbf{Value} & \textbf{Description} \\
\midrule
\multicolumn{3}{@{}l}{\textit{Model and Adaptation}} \\
Base model & Qwen3.5-9B & Initial policy and teacher backbone. \\
LoRA rank / alpha / dropout & 32 / 64 / 0.05 & Adapter rank, scaling, and dropout. \\
LoRA target modules & LM linear layers & Linear layers in the language model. \\
Visual encoder and aligner & Frozen & Excluded from optimization. \\
\midrule
\multicolumn{3}{@{}l}{\textit{Optimization and Batch Settings}} \\
Optimizer & Fused AdamW & Fused parameter updates. \\
Adam $(\beta_1,\beta_2)$ / $\epsilon$ & $(0.9,0.95)$ / $10^{-8}$ & Moment decay and stability constant. \\
Learning rate & $5\times10^{-6}$ & Peak learning rate. \\
Weight decay & 0.1 & Decoupled weight regularization. \\
Scheduler / warmup ratio & Cosine / 0.05 & Cosine decay with 5\% warmup. \\
Training steps & 2,000 & Total optimization updates. \\
Per-device batch size & 1 & Tasks per GPU per microbatch. \\
Gradient accumulation steps & 4 & Microbatches per update. \\
Global batch size & 32 & Tasks per optimization update. \\
\midrule
\multicolumn{3}{@{}l}{\textit{On-Policy Sampling and Distillation}} \\
Samples per prompt & 1 & Student responses per task. \\
Rollout temperature / top-$p$ & 0.5 / 1.0 & Student sampling settings. \\
Distillation temperature & 0.5 & Teacher/student logit temperature. \\
JSD mixture weight & 0.5 & Mixture coefficient in JSD. \\
\midrule
\multicolumn{3}{@{}l}{\textit{Input Limits and Runtime}} \\
Sequence / response limit & 4,096 / 2,048 tokens & Maximum sequence and response lengths. \\
Maximum image pixels & 262,144 & Pixel cap per input image. \\
Base / adapter precision & BF16 / FP32 & Precision of weights and adapters. \\
Gradient checkpointing & Enabled & Reduces activation memory. \\
Training seed / data seed & 42 / 42 & Training and data-order randomness. \\
Number of GPUs & 8 & Devices used for training. \\
\bottomrule
\end{tabular}
\end{table}

\subsection{Evaluation Implementation}
\label{app:eval_protocol}

\mypara{ReKey-Bench Evaluation.}
We use Gemini 3.1 Flash Image~\citep{raisinghani2026nanobanana2}
as the shared image editor $\Phi$.
Keyframe evaluation treats the 784 samples independently,
using fixed benchmark references when available;
some case--stage pairs include alternative candidates.
For video evaluation, we process all three keyframes
of each case sequentially, using the selected preceding
keyframe as the reference for the next decision.
For keyframe alignment, we average atomic-question
scores within each sample and then across samples
within each case. For video alignment, we average
video-question scores within each case.
We then average each type of alignment score across
cases with equal case weights and compute
$\mathcal{S}_{\mathrm{rect}}^{I}$ and
$\mathcal{S}_{\mathrm{imp}}^{V}$ as defined in
Sec.~\ref{sec:eval}.

% \vspace{-1pt}

\mypara{External T2V Evaluation.}
\label{app:external_protocol}
In Tables~\ref{tab:rekey-2} and~\ref{tab:rekey-3}, all methods use MiniMax H3 on
T2V-CompBench and VBench-2.0.
Keyframe-conditioned generation uses Ref2VA,
while Direct and prompt-optimization baselines
use FL2VA.
SSPO performs five optimization rounds.
PhyT2V and NEWTON reuse the Direct initial videos
and each perform one adapted feedback-and-regeneration
round.
For NEWTON, we adapt its publicly released
inference-time loop using the agent listed in the tables.

% \vspace{-2pt}

We fix the scoring procedures across methods.
For T2V-CompBench, we use Qwen3.8-27B for VLM-based
evaluation and retain the original specialized
evaluators for the remaining dimensions.
For VBench-2.0, Qwen3.8-27B evaluates all selected
dimensions according to the benchmark criteria.
Material, Mechanics, and Thermotics receive zero
credit when the required initial condition is not met.
We report the arithmetic mean over the dimensions
in each table.

\section{Additional Qualitative Results}
\label{app:qual_results}

In this section, we present additional keyframe
and video comparisons illustrating how ReKey corrects
keyframe errors and improves downstream videos,
followed by representative failure cases that highlight
its remaining limitations.

\subsection{Keyframe Verification and Rectification}
\label{app:keyframe_qual}

\begin{figure}[!htbp]
    \centering
    \includegraphics[
        width=\linewidth,
        height=0.90\textheight,
        keepaspectratio
    ]{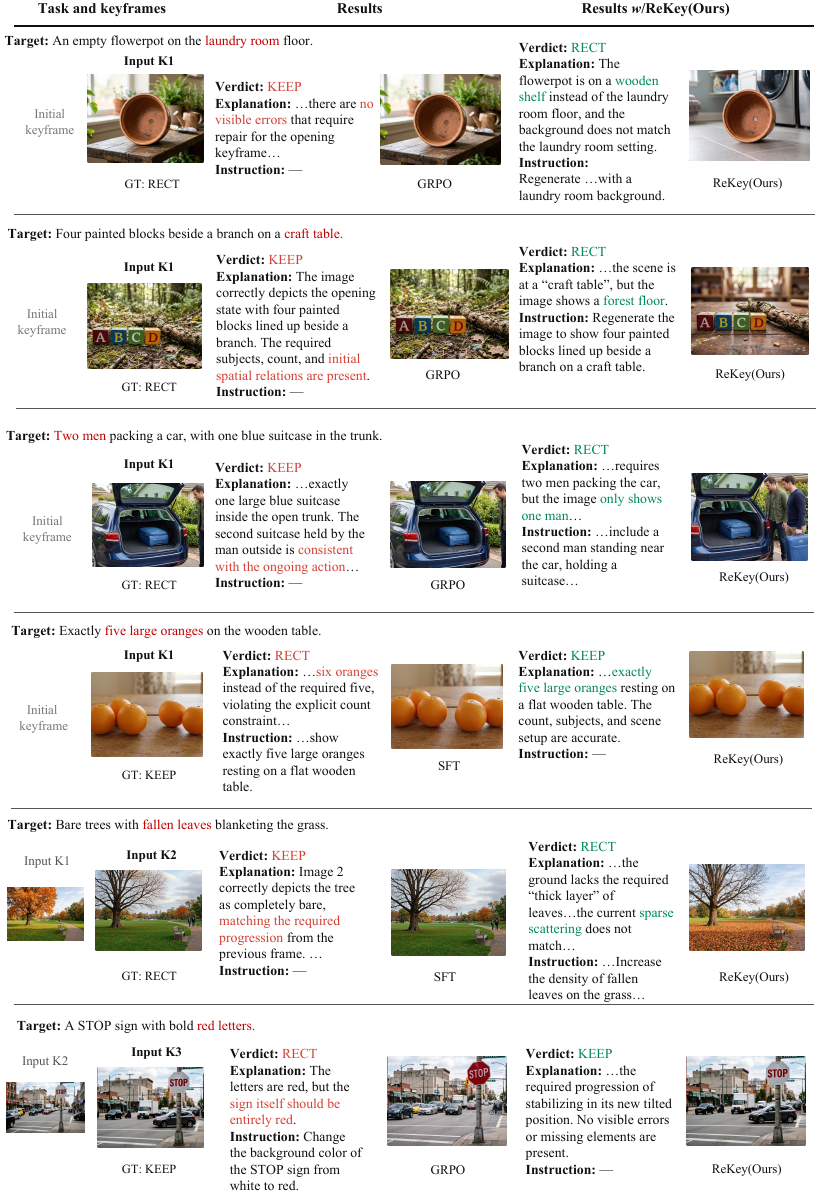}
    \caption{\textbf{Scene and object requirements.}
    Examples show rectification of scene settings, participant
    counts, and ground coverage, as well as preservation of
    keyframes with valid object counts and attributes.
    Each row compares a baseline with ReKey.}
    \label{fig:app_keyframe_scene}
\end{figure}

\begin{figure}[!htbp]
    \centering
    \includegraphics[
        width=\linewidth,
        height=0.90\textheight,
        keepaspectratio
    ]{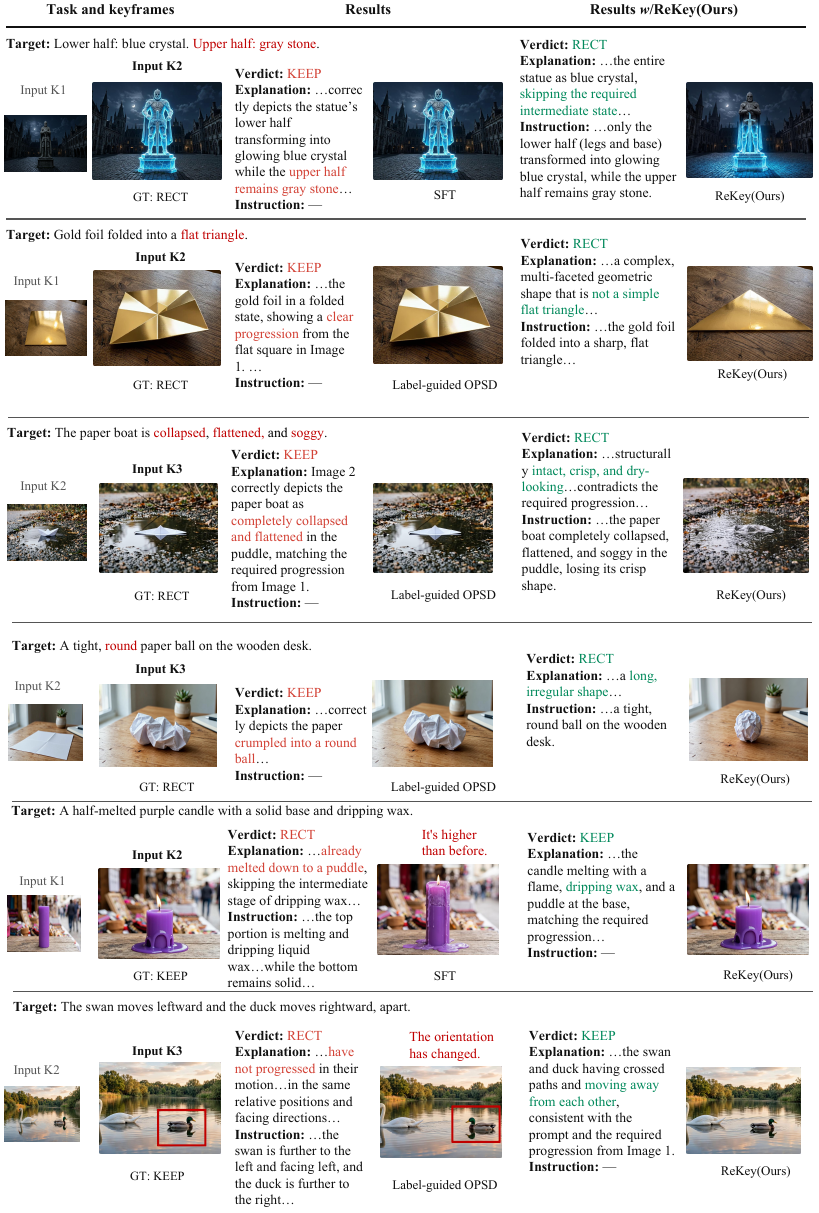}
    \caption{\textbf{Temporal states and motion.}
    Cases cover partial transformations, intermediate shapes,
    final states, and motion directions.
    Comparisons include both rectifying invalid keyframes
    and retaining valid keyframes.
    Each row compares a baseline with ReKey.}
    \label{fig:app_keyframe_state}
\end{figure}

Figures~\ref{fig:app_keyframe_scene}
and~\ref{fig:app_keyframe_state} compare keyframe
verification and rectification across scene settings,
object requirements, and temporal states.
The baselines sometimes overlook incorrect scene settings
or missing participants, while also requesting unnecessary
edits to valid keyframes, such as the five oranges
or the STOP sign with the required red lettering.
ReKey restores the required participants, scene settings,
and intermediate shapes, while avoiding unnecessary edits
to valid object counts, attributes, and intermediate states.

\subsection{Downstream Video Comparisons}
\label{app:video_qual}

\begin{figure}[!htbp]
    \centering
    \includegraphics[
        width=\linewidth,
        height=0.93\textheight,
        keepaspectratio
    ]{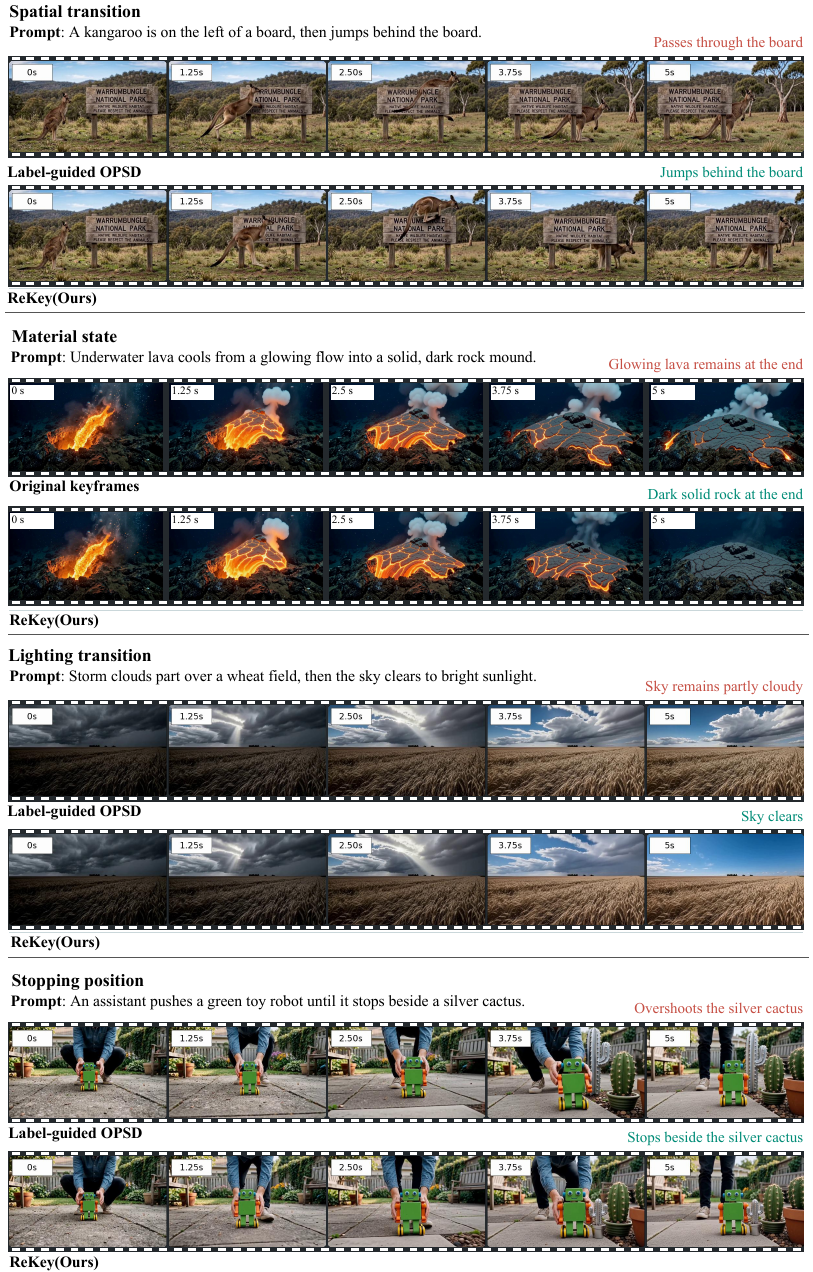}
    \caption{\textbf{Additional downstream video comparisons.}
    Examples show a kangaroo moving behind a board, underwater
    lava cooling, a clearing sky, and a robot stopping beside
    a cactus.
    Paired rows compare the indicated baseline with ReKey
    at matched timestamps.}
    \label{fig:app_video_1}
\end{figure}

\begin{figure}[!htbp]
    \centering
    \includegraphics[
        width=\linewidth,
        height=0.93\textheight,
        keepaspectratio
    ]{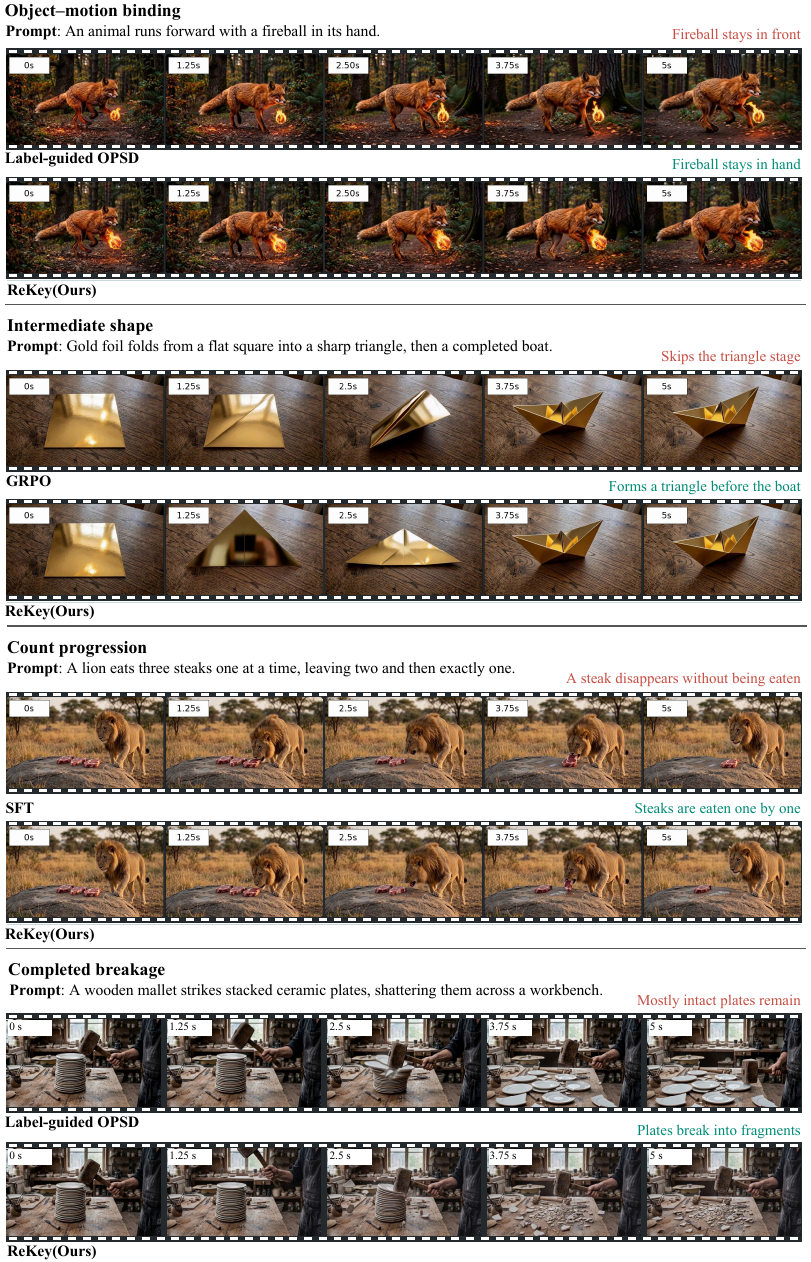}
    \caption{\textbf{Additional downstream video comparisons.}
    Examples show an animal carrying a fireball, staged foil
    folding, sequential steak consumption, and plate breakage.
    Paired rows compare the indicated baseline with ReKey
    at matched timestamps.}
    \label{fig:app_video_2}
\end{figure}

Figures~\ref{fig:app_video_1} and~\ref{fig:app_video_2}
compare how generated videos follow the planned
visual requirements and temporal progression.
The baseline videos illustrate incomplete state changes
and incorrect action outcomes: lava remains glowing
at the end, the sky stays partly cloudy, or the robot
moves past its intended stopping point beside the cactus.
In these examples, ReKey better preserves object--motion
binding and follows the required state changes
and action outcomes, including lava cooling into
dark rock, foil passing through the triangular
folding stage, and a robot stopping beside the cactus.

\subsection{Failure Cases}
\label{app:failure_cases}

\begin{figure}[!htbp]
    \centering
    \includegraphics[
        width=\linewidth,
        height=0.93\textheight,
        keepaspectratio
    ]{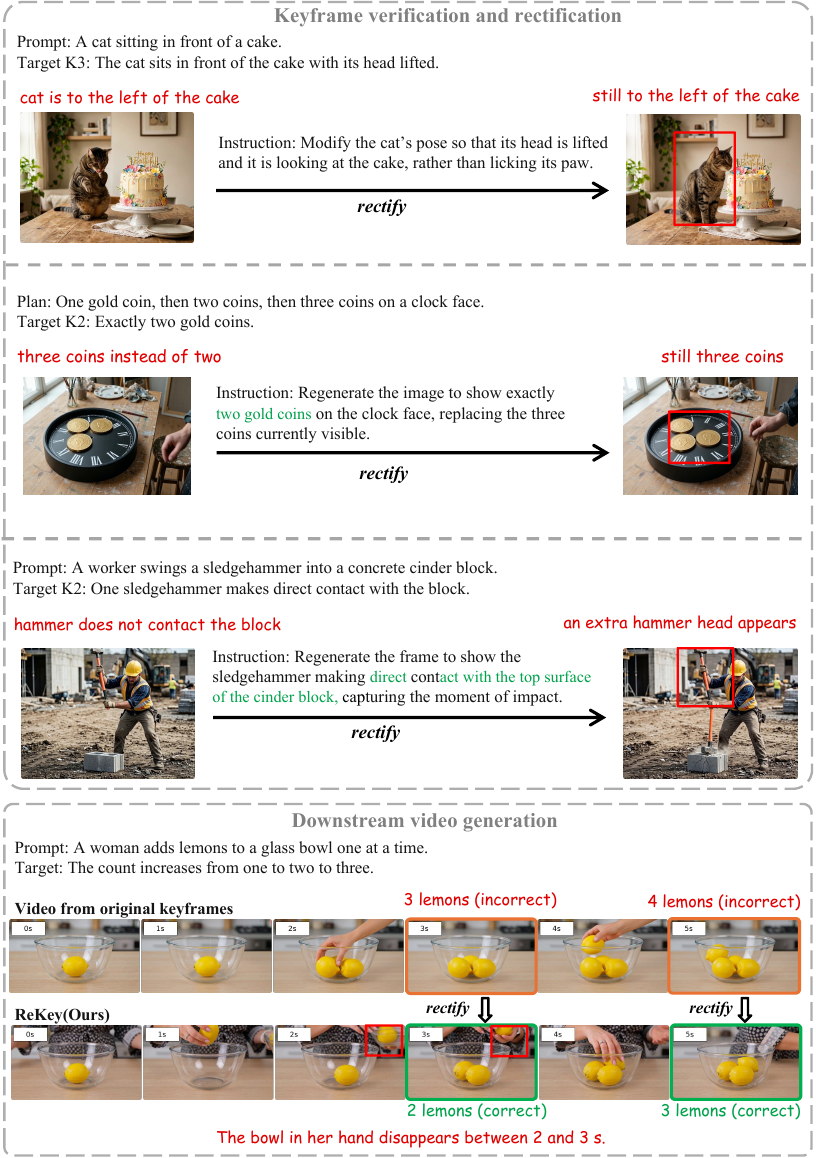}
\caption{\textbf{Failure cases in ReKey-Bench.}
\textbf{Top:} The rectification instruction does not
address the cat's required position in front of the cake;
despite correct instructions, the image editor leaves
three coins instead of two or introduces an extra
hammer head.
\textbf{Bottom:} The generated video shows the required
lemon counts, but the bowl in the woman's hand
disappears between 2 and 3\,s.}
    \label{fig:app_failure_cases}
\end{figure}

Figure~\ref{fig:app_failure_cases} highlights two
remaining limitations.
\textit{(1) Keyframe rectification failures.}
The agent may identify an error but overlook other
violated requirements, leaving its rectification
instruction incomplete. Even with correct rectification instructions, the image editor may fail to produce the intended
changes or introduce new artifacts.
\textit{(2) Temporal inconsistency in video generation.}
Even after the target keyframe errors are corrected,
the video generation model may fail to maintain
temporal continuity and introduce new inconsistencies
between frames.

\clearpage

\clearpage
\section{Prompt Details}
\label{app:prompts}

In this section, we provide the prompt templates used for student
inference, teacher guidance, and evaluation.
Blue text marks variable content; images are attached separately
in the specified order.

\newcommand{\ReKeyKeyframeTemplate}{%
You are verifying a candidate keyframe from a coarse video.\par
\par
\par\textbf{Original prompt:} \rekeypromptfield{\$\{prompt\}}\par
\par
\par\textbf{Target frame:} Frame \rekeypromptfield{\$\{frame\_id\}}\par
\par
\par\textbf{Previous state or transition context:} \rekeypromptfield{\$\{previous\_context\}}\par
\par
\par\textbf{Required progression from the previous keyframe to this keyframe:} \rekeypromptfield{\$\{target\_progression\}}\par
\par
\par\textbf{Attached images:} Image 1 is the previous reference keyframe.\par
Image 2 is the current candidate keyframe to judge.\par
\par
\par\textbf{Task:} Determine whether Image 2 is a valid next keyframe for the original prompt and the intended visual progression from Image 1. If repair is needed, identify the decisive visible error, choose an appropriate repair type, and provide a concrete instruction for correcting Image 2. Use Image 1 only as the previous-state and continuity reference; do not propose a repair for Image 1.\par
\par
\rekeypromptfield{\$\{teacher\_guidance\_block\}}\par
\par
\rekeypromptheading{Judgment criteria:}
\begin{itemize}[leftmargin=1.1em,itemsep=1.5pt,parsep=0pt,topsep=2pt,label=\textendash]
\item Treat the original prompt as the primary requirement. Use the progression text as auxiliary temporal context, and ignore it if it conflicts with the original prompt.
\item Check whether Image 2 contains the required subjects, explicit counts, visible attributes, action-role bindings, spatial relations, and target state.
\item Check whether Image 2 shows the required visible progression from Image 1. Do not require an exact pose or exact timing beyond what the prompt and progression clearly require.
\item Check continuity of subject identity, motion direction, spatial layout, static anchors, scale, viewpoint, and scene structure.
\item Base the decision on clearly visible evidence. Do not infer hidden motion, unseen events, or errors from an ambiguous viewpoint or partial occlusion.
\item Do not require repair for minor artifacts that do not change the prompt meaning, required progression, or continuity.
\end{itemize}
\par
\rekeypromptheading{Repair selection:}
\begin{itemize}[leftmargin=1.1em,itemsep=1.5pt,parsep=0pt,topsep=2pt,label=\textendash]
\item If Image 2 is acceptable, set \rekeypromptcode{needs\_rect=false} and \rekeypromptcode{repair\_type=\textquotedbl{}keep\textquotedbl{}}.
\item Use \rekeypromptcode{repair\_type=\textquotedbl{}local\_edit\textquotedbl{}} only when the required subjects, scene, progression, and continuity are already correct and the remaining problem is localized and low risk.
\item Use \rekeypromptcode{repair\_type=\textquotedbl{}regenerate\textquotedbl{}} when correcting the frame requires changing a main subject, explicit count, action-role binding, required relation, scene, temporal progression, or overall composition.
\item Do not use \rekeypromptcode{local\_edit} to create missing motion, substantially relocate a main subject, or reconstruct the overall scene.
\item If \rekeypromptcode{needs\_rect=true}, make \rekeypromptcode{\textquotedbl{}instruction\textquotedbl{}} concrete and actionable by identifying the target and the required visible change.
\item If \rekeypromptcode{needs\_rect=false}, set \rekeypromptcode{\textquotedbl{}instruction\textquotedbl{}=\textquotedbl{}\textquotedbl{}}.
\end{itemize}
\par
\par\textbf{Respond strictly in the following JSON format:} \rekeypromptfield{\$\{reflection\_json\_schema\}}\par
\par
\rekeypromptfield{\$\{optional\_reasoning\_instruction\}}\par
}

\newcommand{\ReKeyAnchorTemplate}{%
You are verifying the opening keyframe of a keyframe-guided video pipeline.\par
\par
\par\textbf{Original prompt:} \rekeypromptfield{\$\{prompt\}}\par
\par
\par\textbf{Opening plan:} \rekeypromptfield{\$\{initial\_state\}}\par
\par
\par\textbf{Attached image:} The image is the candidate opening keyframe.\par
\par
\par\textbf{Task:} Determine whether the image is a valid opening state for the original prompt. If repair is needed, identify the decisive visible error, choose an appropriate repair type, and provide a concrete instruction for correcting the image.\par
\rekeypromptfield{\$\{teacher\_guidance\_block\}}\par
\rekeypromptheading{Judgment criteria:}
\begin{itemize}[leftmargin=1.1em,itemsep=1.5pt,parsep=0pt,topsep=2pt,label=\textendash]
\item Treat the original prompt as the primary requirement. Use the opening plan only as auxiliary context, and ignore it if it conflicts with the original prompt.
\item Check the required main subjects, explicit counts, visible attributes, action-role bindings, initial spatial relations, and scene setup.
\item Check for unsupported extra main subjects only when they change the prompt meaning.
\item Do not require later motion, completed actions, final outcomes, or late transformations to appear in the opening keyframe.
\item Base the decision on clearly visible evidence. Do not infer hidden events or errors from ambiguous or partially visible content.
\item Do not require repair for minor artifacts that do not change the prompt meaning or opening state.
\end{itemize}
\par
\rekeypromptheading{Repair selection:}
\begin{itemize}[leftmargin=1.1em,itemsep=1.5pt,parsep=0pt,topsep=2pt,label=\textendash]
\item If the opening keyframe is acceptable, set \rekeypromptcode{needs\_rect=false} and \rekeypromptcode{repair\_type=\textquotedbl{}keep\textquotedbl{}}.
\item Use \rekeypromptcode{repair\_type=\textquotedbl{}local\_edit\textquotedbl{}} only when the required subjects, scene, layout, and opening state are already correct and the remaining problem is localized and low risk.
\item Use \rekeypromptcode{repair\_type=\textquotedbl{}regenerate\textquotedbl{}} when correcting the frame requires changing a main subject, explicit count, action-role binding, required relation, scene, opening state, or overall composition.
\item If \rekeypromptcode{needs\_rect=true}, make \rekeypromptcode{\textquotedbl{}instruction\textquotedbl{}} concrete and actionable by identifying the target and the required visible change.
\item If \rekeypromptcode{needs\_rect=false}, set \rekeypromptcode{\textquotedbl{}instruction\textquotedbl{}=\textquotedbl{}\textquotedbl{}}.
\end{itemize}
\par
\par\textbf{Respond strictly in the following JSON format:} \rekeypromptfield{\$\{reflection\_json\_schema\}}\par
\par
\rekeypromptfield{\$\{optional\_reasoning\_instruction\}}\par
}

\newcommand{\ReKeyBriefAssessment}{%
Before providing the JSON response, first inspect the visible image evidence, including temporal continuity when multiple images are provided. Write clear and brief visual reasoning inside \texttt{\textless{}visual\_assessment\textgreater{}}clear and brief visual reasoning\texttt{\textless{}/visual\_assessment\textgreater{}}, then provide the JSON object in the format above. Do not repeat the prompt, plan, previous assessment, or the same evidence.\par
}

\newcommand{\ReKeyOutputSchema}{%
\lstinputlisting[style=rekeypromptjson,firstline=1,lastline=6]{body/app/prompts/output_schema.txt}
}

\newcommand{\ReKeyTeacherLabel}{%
Use the following target-frame decision annotation as an additional check. Verify the candidate decision against the attached images before making the decision. If the annotation conflicts with visible image content, follow the images.\par
\par
Target-frame \rekeypromptcode{needs\_rect}: \rekeypromptfield{\$\{needs\_rect\}}\par
}

\newcommand{\ReKeyTeacherQA}{%
Use the following atomic visual annotations as additional checks. Verify each candidate answer against the attached images before making the decision. If a candidate answer conflicts with visible image content, follow the images.\par
\par
\rekeypromptfield{\$\{details\}}\par
}

\newcommand{\ReKeyTeacherQAPlusSuffix}{%
QA restatement (same questions and candidate answers):\par
\rekeypromptfield{[Repeated QA statements]}\par
}

\newcommand{\ReKeyTeacherQAE}{%
Use the following atomic visual annotations as additional checks. Verify each candidate answer and its evidence against the attached images before making the decision. If an annotation conflicts with visible image content, follow the images.\par
\par
\rekeypromptfield{\$\{details\}}\par
}

\newcommand{\ReKeyImageEvaluation}{%
Evaluate the current benchmark stage using the attached images and the provided yes/no questions.\par
Use only visible image content, the original prompt, and the accepted three-state plan shown below.\par
The original prompt defines the global task semantics; the plan defines the required visible state at this stage.\par
\par
\par\textbf{Attached image mapping:} \rekeypromptfield{\$\{image\_mapping\}}\par
\par
Answer every question independently. Answer yes only when the question's visible claim is satisfied.\par
Use missing only when an attached image is unavailable or unreadable. Do not infer hidden motion beyond the shown images.\par
\par
\rekeypromptheading{Return exactly one JSON object with this schema:}
\lstinputlisting[style=rekeypromptjson,firstline=12,lastline=17]{body/app/prompts/image_evaluation.txt}
\par
\par\textbf{Task metadata:} \rekeypromptfield{\$\{task\_metadata\}}\par
\par
\par\textbf{Questions:} \rekeypromptfield{\$\{questions\}}\par
}

\newcommand{\ReKeyVideoEvaluation}{%
\rekeypromptpart{System:}
Return one JSON object for the video QA request. Do not include markdown, code fences, notes, or chain-of-thought outside JSON.\par
\par
\rekeypromptpart{User:}
Evaluate the attached video against the listed yes/no questions.\par
Use only visible content in the sampled video frames and the original prompt. Answer each question independently. Minor artifacts or style changes are acceptable unless they change the prompt meaning or contradict the question.\par
\par
\rekeypromptheading{Return exactly one valid JSON object matching this schema:}
\lstinputlisting[style=rekeypromptjson,firstline=9,lastline=22]{body/app/prompts/video_evaluation.txt}
\par
\rekeypromptheading{Input:}
\lstinputlisting[style=rekeypromptjson,firstline=25,lastline=40]{body/app/prompts/video_evaluation.txt}
}

\subsection{Student Inference Prompt}
\label{app:student_prompt}

For K2 and K3, Image 1 is the preceding reference keyframe and
Image 2 is the current candidate. K1 uses only the candidate
opening keyframe. The teacher-guidance block is empty during
student inference. The shared visual-assessment instruction
and JSON schema are shown below the K1 template.

\begin{rekeypromptbox}{Student inference: intermediate and final keyframes (K2 / K3)}
\ReKeyKeyframeTemplate
\end{rekeypromptbox}

\clearpage

\begin{rekeypromptbox}{Student inference: opening keyframe (K1)}
\ReKeyAnchorTemplate
\end{rekeypromptbox}

\begin{rekeypromptbox}{Shared response instructions and output schema}
\rekeypromptpart{Visual assessment}
\ReKeyBriefAssessment
\rekeypromptpart{JSON output}
\ReKeyOutputSchema
\end{rekeypromptbox}

\noindent
The visual assessment precedes the JSON response.
\texttt{needs\_rect=true} corresponds to \texttt{RECT},
and \texttt{false} to \texttt{KEEP}.

\clearpage

\subsection{Teacher Guidance}
\label{app:teacher_prompt}

The teacher receives the same task and images as the student.
Label supplies verification labels, QA supplies atomic question--answer
pairs, and QAE adds evidence. QA+ appends repeated QA statements
to match the QAE teacher-prompt length within two text tokens
without adding evidence.

\begin{rekeypromptbox}[rekeycompact]{Privileged teacher guidance}
\rekeypromptpart{Label-guided OPSD}
\ReKeyTeacherLabel
\rekeypromptpart{QA-guided OPSD}
\ReKeyTeacherQA
\rekeypromptpart{QA+-guided OPSD: appended to QA guidance}
\ReKeyTeacherQAPlusSuffix
\rekeypromptpart{QAE-guided OPSD (ReKey)}
\ReKeyTeacherQAE
\rekeypromptpart{Atomic question format}
\begin{lstlisting}[style=rekeypromptjson]
- [scope/criterion]
  Question: atomic question
  Candidate answer: yes or no
  Visual evidence: supporting visual description
\end{lstlisting}
\end{rekeypromptbox}

\subsection{Keyframe Evaluation Prompt}
\label{app:evaluation_prompts}

The evaluator receives the task, atomic questions, and images
with explicit reference and target roles. It returns an answer
and brief visual evidence for each question.

\begin{rekeypromptbox}[rekeycompact]{Keyframe evaluation: visible requirements and QA output}
\ReKeyImageEvaluation
\end{rekeypromptbox}

\clearpage

\subsection{Video Evaluation Prompt}
\label{app:video_evaluation_prompt}

The main ReKey-Bench video evaluator uses Gemini 3.1 Pro
(\texttt{gemini-3.1-pro-preview}) at temperature 0, with a
4,096-token response limit. Each question is evaluated separately
using 32 uniformly sampled frames, resized to a maximum long edge
of 768 pixels and encoded as JPEGs with quality 85.
Sampled frames are attached in temporal order. The \texttt{method} field shown in this template is anonymized in actual evaluation.

\begin{rekeypromptbox}{Video evaluation: system instruction, user prompt, and JSON format}
\ReKeyVideoEvaluation
\end{rekeypromptbox}

\end{document}